\documentclass[10pt,twocolumn,letterpaper]{article}

\usepackage[pagenumbers]{cvpr}

\usepackage{multibib}
\usepackage{tikz}
\usetikzlibrary{shadows}
\newcites{suppl}{References}

\makeatletter
\renewcommand\bibliographysuppl[1]{{%
  \if@filesw\immediate\write\@auxoutsuppl{\string\bibdata{#1}}\fi
  \let\refname\refnamesuppl \let\bibname\refnamesuppl
  \let\usecounter\newusecounter
  \@input@{suppl.bbl}}}

\newif\ifsupp@mainbackrefs \supp@mainbackrefstrue
\newcommand\suppnomainbackrefs{\global\supp@mainbackrefsfalse}
\AtBeginDocument{%
  \let\supp@mainauxout\@auxout
  \let\supp@Hy@backout\Hy@backout
  \def\Hy@backout#1{%
    \ifx\@auxout\@auxoutsuppl  %
      {\let\@auxout\supp@mainauxout\supp@Hy@backout{#1}}%
    \else\ifsupp@mainbackrefs
      \supp@Hy@backout{#1}%
    \fi\fi}}
\makeatother

\newcommand{\rg}[1]{\textcolor{gray}{#1}}

\definecolor{cvprblue}{rgb}{0.21,0.49,0.74}
\usepackage[pagebackref,breaklinks,colorlinks,allcolors=cvprblue]{hyperref}

\input{supp_toc}

\definecolor{mannerAbg}{HTML}{DFFEDD}
\definecolor{mannerBbg}{HTML}{F6D8FC}
\definecolor{mannerCbg}{HTML}{DBEAFD}
\newcommand{\manner}[2]{{\setlength{\fboxsep}{0.8pt}\colorbox{#1}{\strut #2}}}
\newcommand{\mannerA}[1]{\manner{mannerAbg}{#1}}
\newcommand{\mannerB}[1]{\manner{mannerBbg}{#1}}
\newcommand{\mannerC}[1]{\manner{mannerCbg}{#1}}

\newcommand{\aspect}[1]{\raisebox{-0.25ex}{\includegraphics[height=1.1em]{figures/icons/#1.pdf}}}

\newcommand{\paragraphcustom}[1]{\vspace{3pt}\noindent\textbf{#1}}

\def\confName{CVPR}
\def\confYear{2027}

\title{More Than One Way to Crack an Egg: \\ Manner-Conditioned Egocentric Video Generation of Everyday Actions}

\author{Prajwal Gatti$^1$ \quad
Simon Jenni$^2$ \quad
Fabian Caba Heilbron$^2$ \quad
Dima Damen$^1$ \\
$^1$University of Bristol\quad \quad $^2$Adobe Research \\
{\normalsize\href{https://prajwalgatti.github.io/manners/}{\nolinkurl{https://prajwalgatti.github.io/manners/}}}
}

\begin{document}

\twocolumn[{
\maketitle
\vspace{-0.3cm}
\centering
\includegraphics[width=1\textwidth]{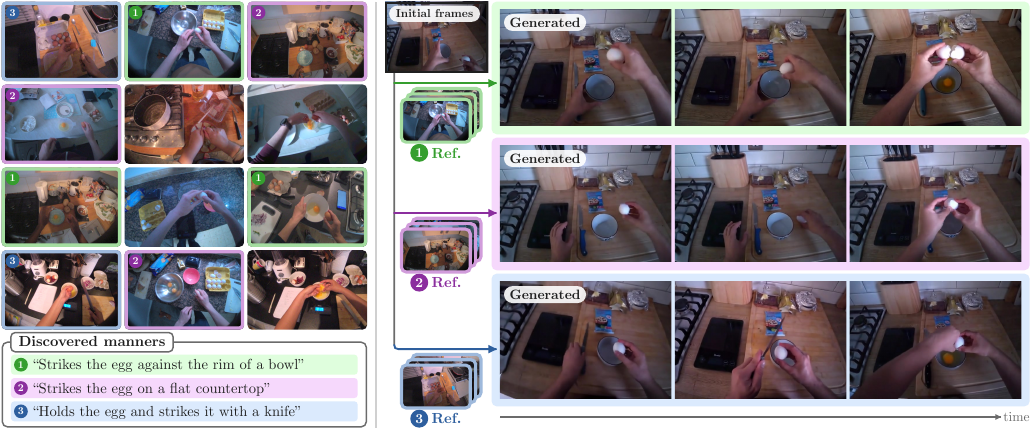}
\captionof{figure}{\textbf{Manner Discovery (left):} From unscripted egocentric video clips of one action (``\textit{crack egg}''), we automatically discover distinct manners in which people perform it (bottom left). We show three distinct manners and their corresponding clips from the discovery (numbered borders). \textbf{Manner-Conditioned Generation (right):}  Given the initial frames of a new scene, our method uses the reference clips of each manner (Ref.) to condition video generation. The three generated rows share the same input scene but differ in the conditioning manner: the egg is cracked \mannerA{against the rim of a bowl}, \mannerB{on a flat countertop}, or \mannerC{with a knife}, while the scene is kept consistent.
}
\label{fig:teaser}
\vspace{0.6cm}
}]

\begin{abstract}
Two people rarely perform the same action the same way. One may use a different grasp, hand, tool, or speed, yet reach the same outcome. We call these different ways of performing an action `manners'. In contrast, current video generators often default to a single common manner when generating daily actions. We introduce manner-conditioned generation, the task of envisaging an action in a desired manner within a given scene. As manners are often hard to describe but easy to demonstrate, we specify each with a few reference videos showing it. To obtain these examples, we automatically discover manners in unscripted egocentric videos, where people act as they habitually would, yielding 610 manners across 50 everyday actions in the HD-EPIC dataset. To control the manner at generation time, we propose manner inversion, which learns a few text-space token embeddings from the reference videos on a frozen video generator. We find that manner is set in the earliest denoising steps, so we learn and apply these manner tokens at high noise levels. We also introduce a tractable benchmark of three contrasting manners per action, over 10 actions. We compute manner accuracy using an MLLM judge that matches each generated video to its manner and vice versa. Our method achieves a manner accuracy of 0.56, surpassing motion transfer (0.44) and text prompting (0.38) baselines, while preserving scene consistency and realism.
\vspace*{-14pt}
\end{abstract}

\section{Introduction}
\label{sec:intro}

There is more than one way to crack an egg. It can be struck on the rim of a bowl, on the countertop, or even with the edge of a knife. We call each of these a \textit{manner}, defined as \emph{a valid execution choice that changes how an action is performed but not its outcome}. Linguists draw a similar line between \emph{manner verbs}, which encode how an action unfolds, and \emph{result verbs}, which encode its end state~\cite{rappaporthovav1998,rappaporthovav2010}. The manner a person chooses reflects their habit, preference, culture, skill, ability, or simply the moment they are in (\eg having one hand busy). 

Video generation models are increasingly used to simulate people acting in the world, as world models for embodied agents~\cite{yang2024unisim,genie4,bruce2024genie,odyssey3,agarwal2026cosmos}, as instructional assistants~\cite{lai2024lego,souvcek2024genhowto,souvcek2025showhowto,hong2025sneakpeek,pu2026show}, and as sources of training data~\cite{jang2025dreamgen,bjorck2025gr00t,ijcai2025p160,gatti2026gen2balance}. Doing so faithfully requires capturing not only \textit{what} people do but also \textit{how} they do it.
Yet we find that current generators tend to miss this human diversity, performing each action in a default manner. Text can steer some of this variation, \eg ``\textit{crack the egg with a knife}'', but much of the manner, such as grip, speed, and motion paths, is easier to demonstrate than to put into words.

Along with conditioning generation on the initial frames of a new scene, we introduce \textit{manner-conditioned generation}, where a few reference videos define the manner, and the generator must perform the action accordingly
(Fig.~\ref{fig:teaser}, right).
To study this task, we need a set of manners per action, each grounded in clips that exhibit it.
Manners arise naturally when people act as they habitually do in their own homes, so we source these clips from unscripted egocentric video.
Because manners vary by action and are not known in advance, we discover them with a multimodal large language model (MLLM), yielding hundreds of manners across everyday actions (Fig.~\ref{fig:teaser}, left).

For this task, we propose \textit{manner inversion}, which learns a manner as token embeddings in the text input space of a frozen video generator. Evaluating manner is itself challenging, as a generated video can show the action convincingly while ignoring the manner.
We therefore build a benchmark where we generate three videos from the same initial frames, each conditioned on a different manner of one action. A video is credited only if an MLLM judge matches it to its manner among the three manners, and vice versa.
Our method follows the manner far more reliably than all baselines while keeping the scene consistent. 

Our key contributions are as follows:
\begin{itemize}
    \item We introduce the task of \textit{manner-conditioned video generation}, where a model must generate an action in a new scene, in the manner shown by a few reference videos.
    \item We present an automatic pipeline that discovers manners in unscripted egocentric videos using an MLLM, yielding 610 manners across 50 everyday actions in HD-EPIC.
    \item We propose \textit{manner inversion}, which learns a manner as a few token embeddings of a frozen video generator. We find that manner, including non-motion aspects such as the tool, hand, and tempo, is set early in denoising, so we learn and apply these tokens mostly at high noise levels.
    \item On our new benchmark, our method improves manner accuracy by 0.12 over the strongest baseline while keeping scene consistency.
    Our high-noise schedule is critical to this performance, raising manner accuracy by 0.22 in our ablation.
\end{itemize}

\section{Related Work}
\label{sec:related_work}

\paragraphcustom{Fine-grained understanding of actions.}
Though we target generation, fine-grained understanding of actions is relevant to our discovery pipeline.
Fine-grained action recognition~\cite{rohrbach2012database,goyal2017something,shao2020finegym} distinguishes \textit{between} actions rather than the manners \textit{within} one.
Multi-verb labelling~\cite{wray2019learning} describes a single action with both result verbs (\eg \textit{open}) and manner verbs (\eg \textit{pull}).
Related works treat adverbs as action modifiers~\cite{doughty2020action} (\eg \textit{quickly} \vs \textit{slowly}), and  recognise~\cite{pang2018human,doughty2022how,moltisanti2023learning} or retrieve~\cite{doughty2020action,hummel2023video} these across videos.
However, they assume a small set of adverbs shared across actions, whereas manners can be open-ended and action-specific. No adverb captures cracking an egg with a knife.
Skill assessment~\cite{gordon1995automated,pirsiavash2014assessing,doughty2018whos,egoexo4d} judges how \textit{well} an action is performed, whereas we treat all manners as equally valid.
Video differencing~\cite{burgess2025video} describes how two action executions differ, for coaching.
Each of these touches on how actions are performed, but none studies manner in its own right.
Datasets reflect the same gap. Unscripted egocentric datasets naturally contain manners, but mostly label \textit{what} is done~\cite{epickitchens100,ego4d}.
HD-EPIC~\cite{hdepic} narrations describe \textit{how} and \textit{why}, but in free form, per clip, and are never contrasted across clips of the same action.
We therefore discover manners within HD-EPIC actions and group its clips by manner.

\paragraphcustom{Conditioning video generation.}
A manner is more specific than an action and less specific than any single performance of it.
Existing conditioning signals specify one or the other.
Text names the action, with opening frames fixing the scene~\cite{agarwal2026cosmos,pu2026show}, but details like grasp or tempo are hard to verbalise and prompted motion is often only loosely followed~\cite{wang2025motif,liu2023fetv,feng2025tc}.
Per-frame conditions dictate the whole performance and must be resupplied for every scene. These include depth, edge or segmentation maps~\cite{wang2018video,zhang2023adding,esser2023structure}, point tracks~\cite{yin2023dragnuwa,geng2025motion}, and, in egocentric video, body pose~\cite{bai2025whole,pallotta2026egocontrol} or hand trajectories~\cite{zhang2026controllable,chen2026handsonworld}.
Motion transfer reproduces the motion of one reference video in a text-described scene~\cite{yatim2024space,ling2025motionclone,pondaven2025video,motioninversion,ren2024customize,jeong2024vmc} or a given frame~\cite{flexiact,kansy2025reenact,sun2024video}.
But one video is still one performance; it cannot show which part of its motion is manner and which is incidental, like camera motion.
Indeed, EgoACT~\cite{ma2026decoupling} filters out clips with visible camera motion, though such motion is common in unscripted egocentric video.
Few-shot motion transfer learns from several reference videos by tuning adapters~\cite{motiondirector,motrans,tan2026synmotion} or temporal layers~\cite{wu2024lamp,materzynska2024newmove,li2026learning}.
However, these works transfer an action (\eg \textit{playing golf}), rather than the manner in which it is performed.
Our references instead show one action in one manner.
Additionally, several methods do not allow conditioning on initial frames in a new scene~\cite{motiondirector,materzynska2024newmove,motrans}, as our task requires.

\paragraphcustom{Learning concepts by inversion.}
Textual inversion keeps the generator frozen and learns a token embedding from a few examples~\cite{textualinversion}. Later work inverts relations~\cite{huang2024reversion} and actions~\cite{huang2024learning,motamed2024lego} in images.
In video, Reenact Anything~\cite{kansy2025reenact} inverts the motion of one clip into per-frame tokens and applies them in sequence to generate a video with that motion.
Our tokens are instead shared across a set of clips, so they learn the manner common to all of them.

Diffusion models fix coarse structure at high noise, early in denoising~\cite{p2weighting,ediffi}, and video models form motion there too~\cite{baherwani2025characterizing,choi2026cmc}. So the noise levels at which tokens are learnt and applied matter.
Prior methods exploit this by oversampling high noise in training~\cite{huang2024reversion,materzynska2024newmove,kansy2025reenact}, adapting the embedding to the noise level~\cite{alaluf2023neural,zhang2023prospect}, or restricting motion fine-tuning and inference to high noise~\cite{baherwani2025characterizing}.
We show that manner is also set at high noise, including its tool, hand use, and tempo. We thus train our tokens mostly at these levels and drop them from the prompt for later denoising steps.

\section{Discovering Manners from Video}
\label{sec:manner_discovery_pipeline}

A manner is a choice, and choices only show when people are free to make them. Unscripted egocentric recordings~\cite{ego4d,epickitchens100,egoexo4d,hdepic} are thus ideal for observing manners, as participants perform daily activities in their own homes, with their preferred tools and without instructions. Of these, we use HD-EPIC~\cite{hdepic}, a dataset of 59K actions from 9 participants, where each action has a manually annotated narration describing what is done, with which object, why and sometimes how. We use these narrations, along with the videos, to automatically discover manners.

\begin{figure*}[t]
  \centering
    \includegraphics[width=1\textwidth]{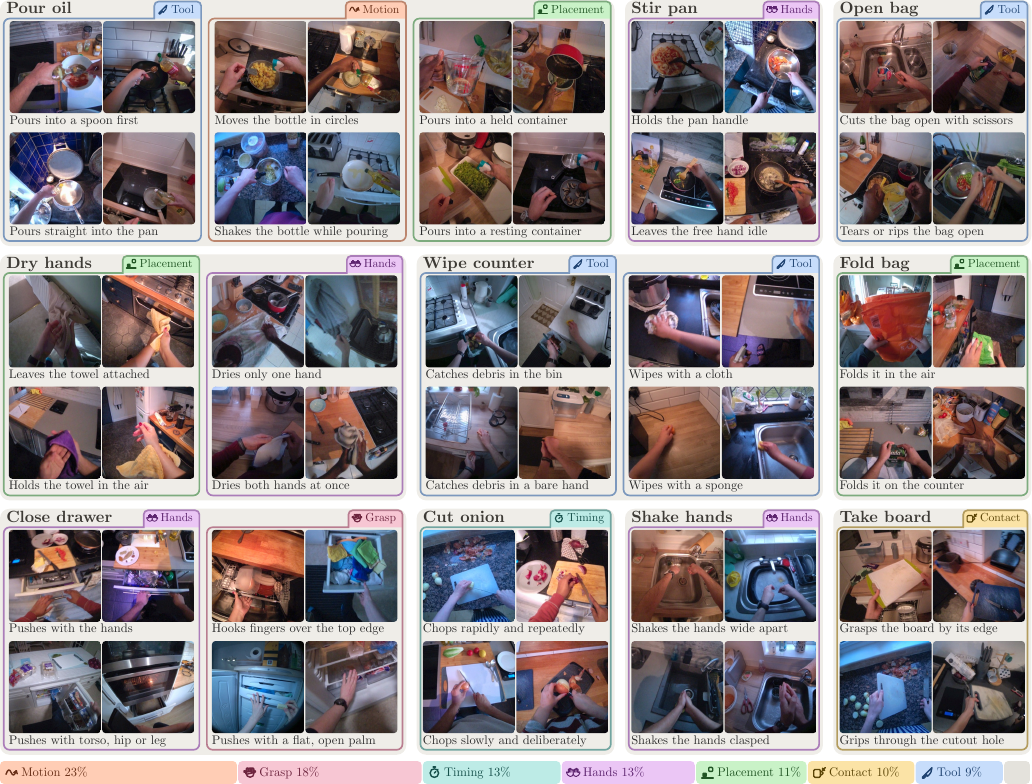}
    \caption{\textbf{Manners discovered for 10 HD-EPIC actions.}
    For each action (bold), we show paired manners contrasting along one aspect (grouped rows) with two frames from clips showcasing the manner in each case along with the manner statement below. Paired manners differ in tool usage \aspect{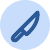}, hand usage \aspect{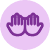}, grasp \aspect{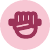}, object contact point \aspect{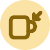}, object placement \aspect{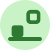}, motion \aspect{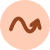}, or timing \aspect{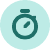}.
    We show the distribution of our discovered manners by these categories (bottom).
    Video examples are provided in Sec.~\ref{sec:supp_video}.}
    \vspace*{-12pt}
  \label{fig:discovered-manners}
\end{figure*}

\paragraphcustom{Setup.}
Each clip $c$ comes with a detailed narration and an action label $a$ as a verb--noun pair such as \textit{crack egg} or \textit{wipe counter}. Let $\mathcal{C}_a$ be all clips of action $a$, from which we discover a set of manners $\mathcal{M}_a$. 
Each manner is indexed by a short \emph{manner statement} $m$ (\eg \textit{``strikes the egg once on the rim of a bowl''}). As a statement alone rarely conveys a manner in full, each $m$ is grounded in the clips $\mathcal{C}_m \subseteq \mathcal{C}_a$ that show it.
A single clip may exhibit several manners (\eg wiping a counter ``\textit{with a sponge}'' while also ``\textit{catching debris in a bare hand}''), so the sets $\mathcal{C}_m$ may overlap.

We discover manners with an MLLM $\Phi$ that takes video clips.
As current MLLMs struggle to isolate subtle differences across many videos simultaneously~\cite{peng2026mvu,li2026crossvid}, we split discovery into proposing and verifying stages, a design used to describe differences between two sets~\cite{dunlap2024describing,burgess2025video}.
We first \emph{propose} candidate manners by contrasting small subsets of $\mathcal{C}_a$, then \emph{verify} each candidate against individual clips, keeping those supported as $\mathcal{M}_a$.
Both stages use the narrations alongside the clips to ground the answers of $\Phi$ and reduce hallucinations. All prompts are provided in Sec.~\ref{sec:supp_prompts_discovery}.

\paragraphcustom{Proposing manners.}
Here, $\Phi$ compares clips of the same action and proposes manner statements, each describing a visible difference in execution in some clips but not others. However, not every difference is a manner. We prompt $\Phi$ to ignore differences forced by the scene, arising from the actor's traits or proficiency (\eg a fumbled \vs clean grasp), or irrelevant to the action (\eg the colour of a knife). As we target generation, we prioritise only execution choices another actor could reproduce in a new scene.

$\Phi$ compares clips through two complementary routes. \emph{From video}, it watches a random pair of clips and proposes manner statements that hold for one but not the other. 
\emph{From text}, it reads the narrations of a random batch of 40 clips and proposes statements that distinguish them.
$\Phi$ merges duplicate and paraphrased statements into candidate manners.

\paragraphcustom{Verifying manners.}
Each candidate manner remains a hypothesis until enough clips are found to support it.
$\Phi$ watches each clip of the action and answers $\Phi(c, m) \in \{\textit{yes}, \textit{no}, \textit{cannot tell}\}$, one candidate per call, as it is less reliable when judging
many statements at once. We keep $\mathcal{C}_m{=}\{c \in \mathcal{C}_a: \Phi(c, m){=}\textit{yes}\}$ and discard candidates with fewer than 5 verified clips. 
This gives high confidence in the selected clips but admittedly can miss some that show the manner; we accept this imperfect recall, as generation needs a clean set of positives rather than every clip of a manner.

\paragraphcustom{Discovered manners.}
As HD-EPIC actions are long-tailed, with many occurring only a few times, we select 50 frequent actions, each with at least 20 clips from at least 5 participants for diversity, giving 6K clips. The pipeline yields 610 manners, a median of 12 per action.
Each manner appears in a median of 5 of the 9 participants, so manners are shared across people, not specific to one person.
Of these manners, 46\% come only from video comparison, 20\% only from text, and 34\% from both, showing the routes are complementary.
In a user study on 60 random manners, 8 users view each manner statement with 5 verified clips and control negatives (clips rejected by $\Phi$), and flag those that do not match. They accept 91.8\% of verified clips, but only 6.7\% of the negatives, confirming high precision (more details in Sec.~\ref{sec:supp_discovery_study}).

Fig.~\ref{fig:discovered-manners} shows a diverse sample of manners across 10 actions.
Many manners contrast along a single aspect of execution, such as the \emph{tool} (wiping with a cloth or a sponge), the \emph{grasp} (closing a drawer with hooked fingers or a flat palm), or the \emph{motion} (circling or shaking the bottle while pouring).
Tagged by $\Phi$, motion (23\%) and grasp (18\%) are the most common of the seven aspects. We will publicly release all discovered manners and their verified clips.

\section{Manner-Conditioned Video Generation}
\label{sec:generation}

Given the opening frames $V_{\text{in}}$ of an egocentric video, an action $a$, and a manner $m$ of that action, the goal is to generate a video $\hat{V}$ in which the camera wearer performs $a$ in manner $m$.
We build on a frozen, pretrained video generator $\mathcal{G}$ conditioned on a text prompt $p$, giving $\hat{V} = \mathcal{G}(V_{\text{in}}, p)$.
An action prompt $p_a$ (\eg ``\emph{A person cuts an onion.}'') produces the action but leaves its manner to the prior of $\mathcal{G}$.
The question is how to represent $m$ and then condition $\mathcal{G}$ on it.

\subsection{Representing a manner}
\label{sec:gen-represent}

We consider three ways to represent $m$.
\emph{(i) As text}, by appending the manner statement (Sec.~\ref{sec:manner_discovery_pipeline}) to $p_a$.
However, manners are easier to demonstrate than describe, and $\mathcal{G}$ often fails to adhere to fine-grained details in complex prompts~\cite{sun2025t2v}.
\emph{(ii) As a single video}, as in~\cite{flexiact,motioninversion}, reproducing the motion of one clip.
This, however, does not separate the manner from everything else the clip shows: the actor, the object instance, the scene, and incidental motion, like camera motion.
\emph{(iii) As a set of videos}: $N$ clips $V_1, {\ldots}, V_N$ from $\mathcal{C}_m$, possibly recorded by different participants, so that what they share is the manner $m$ of action $a$ rather than the scene or exact objects.
We choose \emph{(iii)}, as it frames conditioning as isolating what a few clips have in common, and compare it to \emph{(i)} and \emph{(ii)} in experiments.
We next describe how to condition $\mathcal{G}$ on multiple reference clips.

\begin{figure*}[ht]
  \centering
\includegraphics[width=1\textwidth]{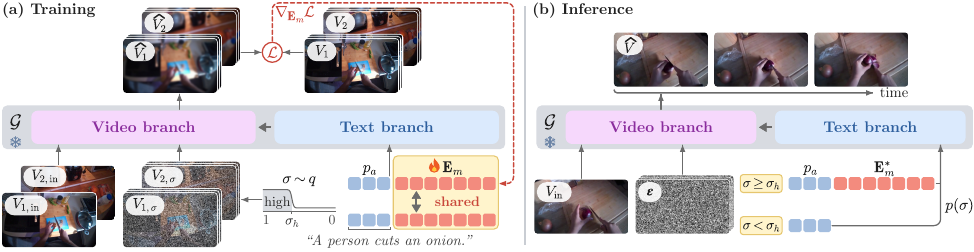}
\vspace*{-18pt}
  \caption{
\textbf{Overview of our method.} (a)~\textbf{Training.} The frozen generator $\mathcal{G}$ receives the action prompt $p_a$ followed by learnable embeddings $\mathbf{E}_m$, shared by all $N$ reference clips of manner $m$ (only two clips shown).
For each clip $V_i$, $\mathcal{G}$ takes its opening frames $V_{i,\text{in}}$ and the clip noised to $V_{i,\sigma}$, with $\sigma \sim q$ weighted to high noise ($\sigma \geq \sigma_h$), and predicts the velocity, shown as the denoised $\hat{V}_i$.
The loss $\mathcal{L}$ against $V_i$ updates only $\mathbf{E}_m$, so it encodes what the clips share. (b)~\textbf{Inference.} From the opening frames $V_{\text{in}}$ of a new scene and noise $\boldsymbol{\epsilon}$, $\mathcal{G}$ generates $\hat{V}$ with the prompt $p(\sigma)$, which uses the learnt $\mathbf{E}^*_m$ only while $\sigma \geq \sigma_h$ and is $p_a$ alone afterwards. Video latents are shown as frames.
  }
  \vspace*{-12pt}
  \label{fig:method}
\end{figure*}

\subsection{Manner inversion}
\label{sec:gen-inversion}

We keep $\mathcal{G}$ frozen and learn a few compact embeddings for $m$ from the $N$ reference clips, following textual inversion~\cite{textualinversion} principles.
A frozen $\mathcal{G}$ retains its ability to render scenes.
Fig.~\ref{fig:method} shows our approach.

\paragraphcustom{Training.} The text branch of $\mathcal{G}$ maps a prompt to a sequence of $d$-dimensional token embeddings which conditions its video branch.
We append $K$ learnable embeddings $\mathbf{E}_m \in \mathbb{R}^{K \times d}$ to the input embeddings of the action prompt, \ie $[\,p_a;\mathbf{E}_m\,]$.
We initialise $\mathbf{E}_m$ with the token embeddings of the phrase ``\emph{The hand moves in a specific way}'', which starts the learnt tokens close to the notion of manner and focused on hand motion, improving performance (ablated in results).

We learn $\mathbf{E}_m$ with the training objective of $\mathcal{G}$, a rectified-flow model~\cite{rectifiedflow,flowmatching} over latents.
For each clip, let $\mathbf{x}$ and $\mathbf{x}_{\text{in}}$ be the latents of the clip $V$ and its initial frames $V_{\text{in}}$. 

A noise level $\sigma \in [0,1]$ is drawn from the distribution $q_\mathcal{G}$ used to train $\mathcal{G}$, and $\mathbf{x}$ is noised as $\mathbf{x}_\sigma = \sigma\boldsymbol{\epsilon} + (1-\sigma)\,\mathbf{x}$ with $\boldsymbol{\epsilon} \sim \mathcal{N}(\mathbf{0}, \mathbf{I})$, so $\sigma {=} 0$ gives the clean latent and $\sigma {=} 1$ pure noise.
The velocity network $v_\theta$ of $\mathcal{G}$ predicts $\boldsymbol{\epsilon} {-} \mathbf{x}$, with loss
\begin{equation}
  \mathcal{L}(V, p) =
  \mathbb{E}_{\sigma \sim q_\mathcal{G},\; \boldsymbol{\epsilon}}
  \big\| v_\theta\big(\mathbf{x}_\sigma, \sigma, \mathbf{x}_{\text{in}}, p\big)
  - (\boldsymbol{\epsilon} {-} \mathbf{x}) \big\|^2 ,
  \label{eq:fm-loss}
\end{equation}
where the opening frames are kept clean and excluded from the loss. $\mathcal{G}$ was trained by minimising Eq.~\eqref{eq:fm-loss} over $\theta$ on captioned videos.
We keep $\theta$ frozen and minimise the same loss over $\mathbf{E}_m$, jointly over the $N$ clips of manner $m$,
\begin{equation}
  \mathbf{E}_m^{*} = \arg\min_{\mathbf{E}_m} \; \frac{1}{N} \sum_{i=1}^{N} \mathcal{L}\big(V_i, [\,p_a;\mathbf{E}_m\,]\big) .
  \label{eq:inversion}
\end{equation}
Since $\mathbf{E}_m$ is shared across the $N$ clips, it captures what their executions have in common, not the details of any one clip. With $p_a$ supplying the action and $V_{i,\text{in}}$ the scene, what remains in common is the manner $m$.

\paragraphcustom{Inference.} In its simplest form, we append the learnt $\mathbf{E}_m^{*}$ to the action prompt and generate from the opening frames of a new scene, giving $\hat{V} = \mathcal{G}(V_{\text{in}}, [\,p_a;\mathbf{E}_m^{*}\,])$.

\subsection{Noise levels for manner inversion}
\label{sec:gen-highnoise}

Diffusion models form the coarse structure at high noise levels and add finer detail as the noise reduces~\cite{ediffi,p2weighting}, and in video, motion forms early in denoising before appearance~\cite{baherwani2025characterizing,choi2026cmc}.
We observe that only tokens learnt and used at high noise levels capture the manner, with the remaining levels barely imparting it.
We therefore train $\mathbf{E}_m$ mostly at high noise and use it only there during inference.
To define high noise, we split the sampling steps of $\mathcal{G}$ into thirds, giving \textit{high} ($\sigma \geq \sigma_h$), \textit{medium} and \textit{low} noise ranges.

\paragraphcustom{Training.}
$\mathcal{G}$ is trained with noise levels drawn from $q_\mathcal{G}$ (Eq.~\ref{eq:fm-loss}), which rarely fall in the \textit{high} range.
For Cosmos~3~\cite{agarwal2026cosmos}, which we use as $\mathcal{G}$, only 8.5\% of draws do, although this range covers a third of the sampling steps.
We instead redefine the noise distribution to draw mostly from the \textit{high} range,
\begin{equation}
  q = (1-\lambda)\,\mathcal{U}[\sigma_h, 1] + \lambda\, q_\mathcal{G} ,
  \label{eq:noise}
\end{equation}
\ie uniformly from the \textit{high} range with probability $1-\lambda$, and from $q_\mathcal{G}$ otherwise. We set $\lambda = 0.2$.
Draws from $q_\mathcal{G}$ across all noise levels are still needed, and without them ($\lambda = 0$), the tokens also absorb the reference scenes and generation drifts from $V_\text{in}$ (shown in ablations).

\paragraphcustom{Inference.}
Since our modified sampling primarily trains $\mathbf{E}_m^{*}$ at the \textit{high} noise range, we restrict its usage during inference to the same range, to avoid visual artefacts like washed-out colours.
We include $\mathbf{E}_m^{*}$ in the prompt only as follows (Fig.~\ref{fig:method}b),
\begin{equation}
  p(\sigma) =
  \begin{cases}
    [\,p_a;\mathbf{E}_m^{*}\,] & \text{if } \sigma \geq \sigma_h, \\
    p_a & \text{otherwise.}
  \end{cases}
  \label{eq:read}
\end{equation}
As $\sigma$ decreases from $1$ to $0$ over the denoising steps, $\mathbf{E}_m^{*}$ sets the manner in the first steps, after which $p_a$ alone guides the rest. We also ablate this choice in experiments.

\section{Experiments}
\label{sec:experiments}

\paragraphcustom{Implementation details.} $\Phi$ is Gemini 3.1 Pro~\cite{gemini31pro}, run at temperature 0 on videos sampled at 16\,fps.
The video generator $\mathcal{G}$ is Cosmos 3 Nano~\cite{agarwal2026cosmos}, which has been trained on large-scale egocentric videos. It generates 97 frames at $832{\times}480$ conditioned on the 5 frames of $V_{\text{in}}$.
Each $\mathbf{E}_m$ has $K{=}7$ embeddings and is learnt from $N{=}5$ clips for 3000 iterations with AdamW (learning rate $10^{-3}$), on one NVIDIA H100. Hyperparameters are selected on a few held-out manners outside the benchmark.
$q_\mathcal{G}$ is the noise distribution of Waver~\cite{zhang2025Waver} with shift 5, as used in Cosmos 3.
Sampling uses 35 UniPC~\cite{zhao2023unipc} steps with shift 10 and guidance scale 6 against the default negative prompt, and the high range, ${\sigma \geq \sigma_h = 0.96}$, covers the first 11 (out of 35) steps, about a third.
The MLLM judge is Gemini 4 Argon~\cite{gemini4argon} (temperature 0, 16 fps, \textit{high} thinking), which reports stronger video understanding but was released after we concluded the discovery process.
We found little difference on a sample in using it for manner discovery.

\subsection{Evaluation}
\label{subsec:evaluation}

\paragraphcustom{Benchmark.} 
Because inversion and generation are computationally expensive, we match the evaluation scale of prior customisation methods, which use 10--30 concepts~\cite{dreambooth,motrans,huang2024reversion,wei2024dream}.
We invert 30 manners from 10 HD-EPIC actions discovered in Sec.~\ref{sec:manner_discovery_pipeline}, each with three contrasting manners.
For each manner, $N{=}5$ reference clips are sampled from $\mathcal{C}_m$.
Each action has 5--6 test clips from participants unseen in its reference clips.
Starting from each test clip, we generate three videos, each conditioned on a different manner but sharing $V_\text{in}$.
In total, we generate 477 manner-conditioned videos (159 conditions, 3 sampling seeds each).
We list the full benchmark in Sec.~\ref{sec:supp_benchmark} and will release it publicly.

\begin{figure}[t]
  \centering
    \includegraphics[width=1\linewidth]{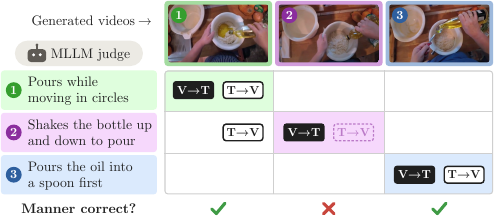}
    \vspace*{-16pt}
    \caption{\textbf{Manner accuracy metric.} Three videos are generated from one scene, each in a different manner (numbered colours). 
    Shown a video, the MLLM judge picks one of the manner statements (V$\rightarrow$T, one per column).
    Also given a sentence, the judge picks one of the videos (T$\rightarrow$V, one per row).
    Video~2 passes V$\rightarrow$T, but statement~2 is incorrectly matched to video~1 (dashed).}
    \vspace*{-12pt}
  \label{fig:metric}
\end{figure}

\paragraphcustom{Metrics.} We evaluate generations with three metrics for manner correctness, scene consistency, and realism. \textbf{(1)~Manner~accuracy} measures whether a video shows its intended manner. 
Following the evaluation in~\cite{perrett2024unique}, we jointly evaluate all three manners conditioned on the same $V_{\text{in}}$: $(m_1, \hat{V}_1)$, $(m_2, \hat{V}_2)$ and $(m_3, \hat{V}_3)$.
\emph{(i)} \textbf{V$\rightarrow$T}: we ask the MLLM judge (Gemini 4 Argon~\cite{gemini4argon}, prompts in Sec.~\ref{sec:supp_prompts_judge}) to consider each generated video $\hat{V}_i$ and decide which of the three manners $m_1, m_2, m_3$ is represented in the generation. Failure to retrieve the corresponding condition $m_i$ implies the manner is not clearly evident in the generated video.
However, a random match to the manner can still occur.
We thus also evaluate
\emph{(ii)}~\textbf{T$\rightarrow$V}: we ask the judge to now consider each manner $m_i$ and the three generated videos $\hat{V}_1,\hat{V}_2,\hat{V}_3$.
Only the corresponding video $\hat{V}_i$ should be selected in each case $m_i$, as the manners are contrastive.
Fig.~\ref{fig:metric} shows how the two complement each other. We combine them into \textbf{Acc.}, which counts a video as correct only if both its V$\rightarrow$T and T$\rightarrow$V matches are correct (chance $1/9$).
We validate this MLLM judge against human annotators.
\textbf{(2)~Scene~consistency}, following~\cite{souvcek2025showhowto}, checks that generation keeps the scene of $V_\text{in}$.
We take the last generated frame (which assesses maximum drift from the initial frames) and retrieve its nearest neighbour by DINOv2~\cite{oquab2024dinov} features among 900 frames, 100 from each of the 9 HD-EPIC kitchens.
We report how often this comes from the kitchen of $V_\text{in}$ (chance $1/9$).
\textbf{(3) Realism} is measured by FVD~\cite{unterthiner2019fvd} against held-out HD-EPIC clips.
Further details are provided in Sec.~\ref{sec:supp_metrics}.

\begin{table}[t]
  \centering
  \footnotesize
  \setlength{\tabcolsep}{3.4pt}
  \newcommand{\ind}{\hspace{0.7em}}
  \begin{tabular*}{\linewidth}{@{\extracolsep{\fill}}lccccr@{}}
    \toprule
    & \multicolumn{3}{c}{Manner\,$\uparrow$} & Scene\,$\uparrow$ & \\
    \cmidrule(lr){2-4}
    Method & V$\to$T & T$\to$V & Acc. & Cons. & FVD\,$\downarrow$ \\
    \midrule
    \multicolumn{6}{@{}l}{\textit{Single-video motion transfer}} \\
    \ind MotionInversion$^\dagger$~\cite{motioninversion} & 0.39 & 0.41 & 0.19 & 0.09 & 2067.9 \\
    \ind FlexiAct~\cite{flexiact} & 0.53 & 0.50 & 0.32 & 0.84 & 570.2 \\
    \ind EgoACT$^\dagger$~\cite{ma2026decoupling} & 0.38 & 0.37 & 0.20 & 0.11 & 917.7 \\
    \addlinespace[2pt]
    \multicolumn{6}{@{}l}{\textit{Multi-video motion transfer}} \\
    \ind LAMP~\cite{wu2024lamp} & 0.47 & 0.53 & 0.28 & 0.72 & 774.5 \\
    \ind MotionDirector$^\dagger$~\cite{motiondirector} & 0.47 & 0.52 & 0.30 & 0.07 & 1654.0 \\
    \ind FLASH~\cite{li2026learning} & \underline{0.61} & \underline{0.64} & \underline{0.44} & 0.52 & 667.7 \\
    \addlinespace[2pt]
    \multicolumn{6}{@{}l}{\textit{Inversion-based}} \\
    \ind Textual Inversion~\cite{textualinversion} & 0.43 & 0.45 & 0.29 & \underline{0.91} & \textbf{516.3} \\    \ind NeTI~\cite{alaluf2023neural} & 0.45 & 0.47 & 0.28 & 0.89 & 551.0 \\
    \ind \textbf{Ours} & \textbf{0.68} & \textbf{0.69} & \textbf{0.56} & \textbf{0.93} & \underline{550.1} \\
    \midrule
    \rg{Real reference clips} & \rg{0.87} & \rg{0.87} & \rg{0.77} & \rg{0.95} & \rg{194.6} \\
    \rg{Random chance} & \rg{0.33} & \rg{0.33} & \rg{0.11} & \rg{0.11} & \multicolumn{1}{c@{}}{\rg{--}} \\    \bottomrule
  \end{tabular*}
    \caption{\textbf{Comparison with baselines on manner-conditioned generation.} Ours has the highest manner accuracy while keeping the scene. $^\dagger$Not conditioned on the opening frames $V_{\text{in}}$. Grey rows are references. Averaged over 3 seeds.}
  \label{tab:main}
  \vspace{-11pt}
\end{table}
  \vspace{10pt}

\begin{figure*}[t]
  \centering
    \includegraphics[width=1\textwidth]{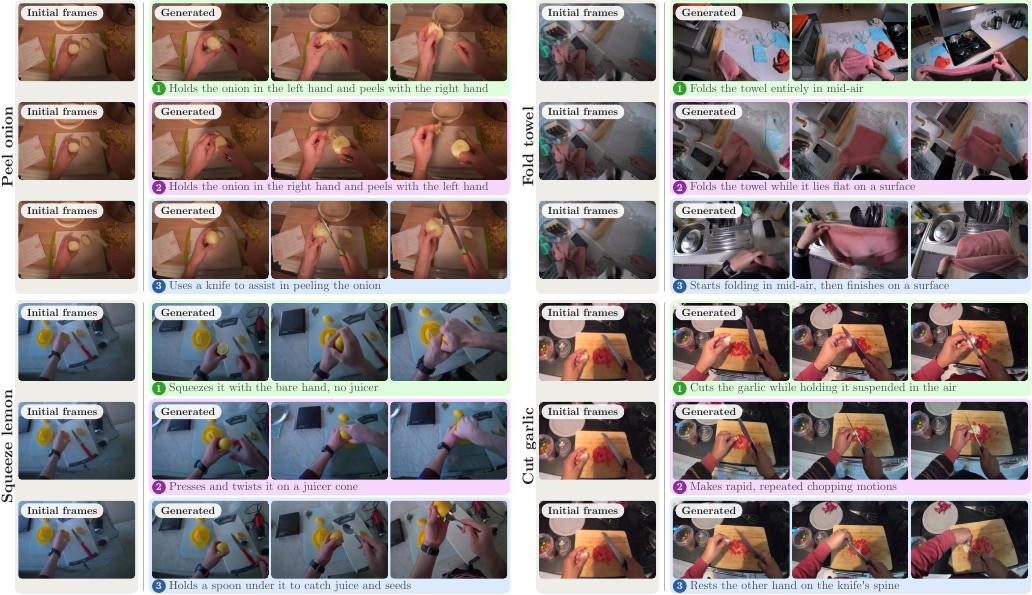}
    \vspace*{-18pt}
    \caption{\textbf{Qualitative results of our method.} From the same initial frames, our method generates each action in three discovered manners, each learnt from five reference clips 
    (not shown here).
    Statements (shortened) are provided for the reader only.}
    \vspace*{-12pt}
  \label{fig:qualitative-results}
\end{figure*}

\subsection{Results}
\label{subsec:results}

\paragraphcustom{Baselines.} We compare against state-of-the-art motion transfer and inversion baselines (details in Sec.~\ref{sec:supp_baselines}).
\textit{(1)~Single-video motion transfer} (MotionInversion~\cite{motioninversion}, FlexiAct~\cite{flexiact}, EgoACT~\cite{ma2026decoupling}) reproduces the motion of one reference clip, so we run each method once per clip and average over the $N$ runs.
\textit{(2) Multi-video motion transfer} (LAMP~\cite{wu2024lamp}, MotionDirector~\cite{motiondirector}, FLASH~\cite{li2026learning}) learns jointly from the $N$ clips.
\textit{(3) Inversion} (Textual Inversion~\cite{textualinversion}, NeTI~\cite{alaluf2023neural}) learns text tokens from the $N$ clips, with NeTI adding a mapping network for capacity. Both use the same $\mathcal{G}$, initialisation, and $p_a$ as ours.
(1) and (2) use their released generators, as they are architecture-specific and non-trivial to adapt to $\mathcal{G}$\footnote{Reenact Anything~\cite{kansy2025reenact} and SynMotion~\cite{tan2026synmotion} have no public training code, hence excluded.}, and MotionInversion, EgoACT, and MotionDirector cannot take $V_\text{in}$, so their scene metric is expected to be at chance.
We also evaluate the real reference clips of each manner and report chance.

\begin{table}[t]
  \centering
  \footnotesize
  \setlength{\tabcolsep}{4pt}
  \resizebox{\linewidth}{!}{
  \begin{tabular}{@{}lccc@{}}
    \toprule
    & Manner & Scene & \\
    Manner given as & Acc.\,$\uparrow$ & Cons.\,$\uparrow$ & FVD\,$\downarrow$ \\
    \midrule
    None ($p_a$ only)            & 0.11 & \textbf{0.96} & \underline{587.1} \\
    Text condition (Ref. clips captioned by $\Phi$)    & 0.26 & \underline{0.95} & 642.4 \\
    Text condition (discovered statement)   & \underline{0.38} & \underline{0.95} & 606.6 \\
    Inverted from Ref. clips $\mathbf{E}_m$ (\textbf{ours})      & \textbf{0.56} & 0.93 & \textbf{550.1} \\
    \bottomrule
  \end{tabular}}
  \caption{\textbf{Comparison against text prompting.} Conditioning manner in text appended to $p_a$, or inverted from its reference clips (ours). Evaluated on the full benchmark, averaged over 3 seeds.}
  \label{tab:text-baselines}
  \vspace*{-12pt}
\end{table}

\paragraphcustom{Comparative results.} We present results in Tab.~\ref{tab:main}.
Single-video motion transfer reaches at most 0.32 manner accuracy, as one clip cannot separate the manner from the rest of its motion. 
Multi-video motion transfer sees all $N$ clips and can capture more of the manner, but at the cost of the scene. FLASH is the strongest baseline at 0.44 yet drifts far from $V_\text{in}$ (0.52), as it tends to copy appearance details from the reference clips.
Inversion baselines maintain scene consistency (0.91 and 0.89) as $\mathcal{G}$ stays frozen, but achieve only 0.29 manner accuracy at best.
Our method, with an emphasis on high noise levels, reaches 0.56, +0.12 over FLASH, while keeping the scene (0.93 \vs 0.52), with realism comparable to other methods built on $\mathcal{G}$.
Real reference clips reach 0.77, a practical reference for what the judge resolves.

\begin{table}[t]
  \centering
  \footnotesize
  \setlength{\tabcolsep}{4pt}
  \begin{tabular*}{\linewidth}{@{\extracolsep{\fill}}lccc@{}}
    \toprule
    & Manner & Scene & \\
    Variant & Acc.\,$\uparrow$ & Cons.\,$\uparrow$ & FVD\,$\downarrow$ \\
    \midrule
    \textbf{Ours}                                         & \textbf{0.47} & \textbf{0.87} & 483.5 \\
    (a) w/o multiple clips ($N{=}1$)                 & 0.35 & 0.75 & 489.7 \\
    (b) w/o action prompt ($p_a$)      & 0.42 & 0.85 & \textbf{483.3} \\
    (c) w/o noise schedule ($q_\mathcal{G}$, all steps) & 0.25 & 0.81 & 528.5 \\
    \bottomrule
  \end{tabular*}
  \caption{\textbf{Ablation of our method design.} Each row removes one component, so $\mathbf{E}_m$ must also absorb what that component explained. Subset of 5 actions, averaged over 3 seeds.}
  \vspace*{-12pt}
  \label{tab:our_method}
\end{table}

\begin{table*}[ht!]
  \footnotesize
  \setlength{\tabcolsep}{3pt}
  \begin{minipage}[t]{0.275\linewidth}
    \centering
    \begin{tabular}[t]{@{}lccc@{}}
      \toprule
      Number of & Manner & Scene & \\
      reference clips & Acc.\,$\uparrow$ & Cons.\,$\uparrow$ & FVD\,$\downarrow$ \\
      \midrule
      $N{=}1$          & 0.35 & 0.75 & 489.7 \\
      $N{=}3$          & 0.43 & 0.80 & 511.5 \\
      $N{=}5$ (\textbf{ours})   & \textbf{0.47} & \textbf{0.87} & \textbf{483.5} \\
      $N{=}10$         & 0.46 & 0.83 & 520.9 \\
      \bottomrule
    \end{tabular}
    \vspace*{-6pt}
    \caption{\textbf{Number of reference clips $N$.} Manner accuracy and scene consistency rise up to $N=5$ clips (our default), with no further gain observed at $N=10$.}
    \label{tab:abl_n}
  \end{minipage}\hfill
  \begin{minipage}[t]{0.325\linewidth}
    \centering
    \begin{tabular}[t]{@{}lccc@{}}
      \toprule
      & Manner & Scene & \\
      Noise range & Acc.\,$\uparrow$ & Cons.\,$\uparrow$ & FVD\,$\downarrow$ \\
      \midrule
      All & 0.25 & 0.81 & 528.5 \\
      Low                     & 0.11 & \textbf{0.94} & 702.3 \\
      Medium                  & 0.14 & 0.93 & 706.5 \\
      High (\textbf{ours})             & \textbf{0.47} & 0.87 & \textbf{483.5} \\
      \midrule
      High, used at all steps & 0.42 & 0.79 & 493.9 \\
      High, $\lambda{=}0$     & 0.40 & 0.79 & 486.0 \\
      \bottomrule
    \end{tabular}
    \vspace*{-6pt}
    \caption{\textbf{Noise levels for manner inversion.} Range in which $\mathbf{E}_m$ is trained and used (top), and variants of \textit{High} (bottom).}
    \label{tab:noise}
  \end{minipage}\hfill
  \begin{minipage}[t]{0.365\linewidth}
    \centering
    \begin{tabular}[t]{@{}lccc@{}}
      \toprule
      & Manner & Scene & \\
      Manner tokens ($\mathbf{E}_m$) & Acc.\,$\uparrow$ & Cons.\,$\uparrow$ & FVD\,$\downarrow$ \\
      \midrule
      $K{=}1$          & 0.24 & 0.83 & 554.9 \\
      $K{=}3$          & 0.34 & 0.84 & 544.6 \\
      $K{=}7$ (\textbf{ours})   & \textbf{0.47} & \textbf{0.87} & \textbf{483.5} \\
      $K{=}14$         & 0.46 & 0.77 & 486.0 \\
      \midrule
      $K{=}7$, w/o init           & 0.42 & 0.79 & 543.9 \\
      $K{=}7$, unrelated-prompt init & 0.41 & 0.76 & 522.4 \\
      \bottomrule
    \end{tabular}
    \vspace*{-6pt}
    \caption{\textbf{Number and initialisation of manner tokens.} Ours initialises $K{=}7$ tokens from ``\emph{The hand moves in a specific way}''.}
    \label{tab:abl_k}
  \end{minipage}
  \vspace{-10pt}
\end{table*}

\paragraphcustom{Comparison against text prompting.} Tab.~\ref{tab:text-baselines} compares our approach against describing the manner in the prompt, with the same $\mathcal{G}$ and $V_\text{in}$. With $p_a$ alone, $\mathcal{G}$ performs each action in a default manner, so accuracy falls to chance (0.11).
We pass reference clips to an MLLM $\Phi$ to caption the manner, with a prompt (Sec.~\ref{sec:supp_prompts_caption}) that explains what manners are.
We also compare against using the discovered manner statement (Sec.~\ref{sec:manner_discovery_pipeline}).
As we anticipated, text-only conditioning struggles to reliably control manner in both cases.

\begin{figure}[t]
  \centering
    \includegraphics[width=1\linewidth]{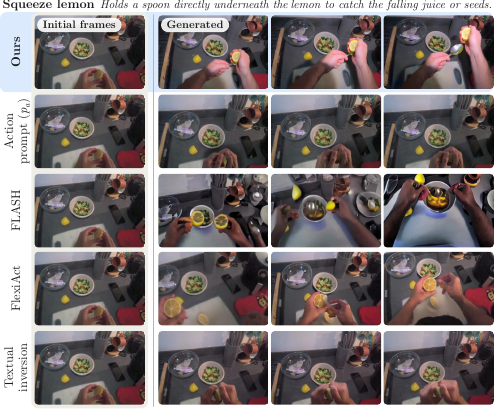}
    \vspace*{-16pt}
    \caption{\textbf{Comparison with baselines} on the action \textit{squeeze lemon} while \textit{holding a spoon underneath} (full manner statement on top), from the same initial frames. More baselines in Sec.~\ref{sec:supp_more_baselines}.}
    \vspace*{-12pt}
  \label{fig:qualitative-results-baselines}
\end{figure}

\paragraphcustom{Qualitative results.} Beyond Fig.~\ref{fig:teaser}, Fig.~\ref{fig:qualitative-results} shows manner-conditioned generations for further actions.
Fig.~\ref{fig:qualitative-results-baselines} compares methods on squeezing a lemon while holding a spoon underneath. Only our method generates the action being performed with this manner. With action prompt $p_a$ alone, $\mathcal{G}$ defaults to squeezing by hand. FLASH attempts the manner but turns the lemons into spoons midway, while FlexiAct and Textual Inversion fail to show it.

\paragraphcustom{User studies.}
\textbf{(1)~Judge validation.} 10 users answer the judge's two questions on the 159 benchmark generations of our method from one seed.
They agree with the judge (Cohen's $\kappa{=}0.63$) nearly as well as with each other ($\kappa{=}0.71$), while an alternative MLLM, Qwen3-VL~\cite{bai2025qwen3}, agrees less ($\kappa{=}0.46$, more details in Sec.~\ref{sec:supp_metrics_manner}).
\textbf{(2)~Manner preference.} We compare methods by user preference.
Given three reference clips and the statement of a manner, 10 users see two videos, one from our method and one from a baseline or a real clip of the manner, and pick which better shows the manner. Over 360 comparisons on 30 manners, ours is preferred over FLASH, FlexiAct, and Textual Inversion in 81.1\%, 88.9\%, and 92.2\% of cases (50\% is parity), confirming the judge's ranking, and is chosen over a real clip in 37.8\%. In both studies, at least 3 users rated each question. More details on both user studies are provided in Sec.~\ref{sec:supp_user_studies}.

\section{Ablations}
\label{sec:ablations}
We ablate our method on a subset of 15 manners (5 actions) from the full benchmark. Scores are averaged over 3 seeds.

\paragraphcustom{Method design.} Our method combines multiple reference clips, the action prompt, and the high-noise schedule. Tab.~\ref{tab:our_method} removes each in turn. (a) A single reference clip represents the manner poorly (0.35), and scene consistency drops to 0.75 as the tokens absorb the reference scene. (b) Without $p_a$, $\mathbf{E}_m$ must also encode the action, and accuracy drops to 0.42. (c)~The high-noise schedule has the largest impact, as accuracy falls to 0.25 with the original $q_\mathcal{G}$ and using $\mathbf{E}_m$ at all inference steps. We further analyse (a) and (c) below.

\paragraphcustom{Number of reference clips.} In Tab.~\ref{tab:abl_n}, we sample 10 clips
per manner and use subsets of them, each contained in the next, so that larger $N$
only adds clips.
With $N{=}1$, manner
accuracy drops to 0.35 and scene consistency to 0.75. Manner accuracy rises with
$N$ up to $N{=}5$. At $N{=}10$, accuracy is comparable, but scene consistency and realism
slightly degrade. We speculate that inversion optimisation is harder to achieve with 10 clips.

\paragraphcustom{Noise window.}
In Tab.~\ref{tab:noise} we train $\mathbf{E}_m$ mostly in one noise range
(Eq.~\ref{eq:noise}) and use it only in that range during sampling
(Eq.~\ref{eq:read}). At low or medium noise, the tokens learn the manner poorly, leaving accuracy near chance while scene
consistency stays high. 
This confirms that $\mathcal{G}$ sets the manner early in denoising. Inversion at all noise levels ($q_\mathcal{G}$) reaches only 0.25. Both parts of our design are needed (bottom rows), as using the tokens at every step or training without $q_\mathcal{G}$ ($\lambda{=}0$) lowers manner accuracy and scene consistency. We sweep the threshold $\sigma_h$ value in Sec.~\ref{sec:supp_noise_ablations}.

\paragraphcustom{Manner tokens.}
In Tab.~\ref{tab:abl_k}, we vary the token count $K$ and initialisation. Accuracy rises from 0.24 with a single token to 0.47 with $K{=}7$.
Doubling $K$ lowers scene consistency to 0.77. Without our initialisation, accuracy falls.

\paragraphcustom{Transferring manners across actions.}
Learnt tokens $\mathbf{E}_m$ also transfer to related actions, \eg a manner learnt for cutting an onion carries over to a mushroom or tomato. As this is best shown in video, we include results in Sec.~\ref{sec:supp_video}.

\section{Conclusion}

We introduce manner-conditioned generation, where a few reference clips define how an action should be performed.
We discover manners in unscripted egocentric video, and propose manner inversion, which trains manner tokens from reference clips early in denoising.
On the new benchmark, our method follows the manner more reliably than all baselines, though a gap to real clips remains.
We hope our manners and benchmark shift attention from what action a model generates to how it is performed, towards world models that simulate the diversity of how people act.

\section*{LLM Usage Statement}
In this work, we used LLMs in two ways.
\textbf{(1) As research components.} Multimodal LLMs are part of our data pipeline, baselines, and evaluation, as described in the paper.
Gemini~3.1~Pro~\cite{gemini31pro} discovers the manners and tags their aspects (Sec.~\ref{sec:manner_discovery_pipeline}), and captions reference clips for the text-prompting baseline (Tab.~\ref{tab:text-baselines}). The discovered manners are also verified in a user study.
Gemini~4~Argon~\cite{gemini4argon} judges manner accuracy (Sec.~\ref{subsec:evaluation}) and is validated against human annotators (Sec.~\ref{subsec:results}).
\textbf{(2) As assistants.} We used Claude to assist in writing code, visualisation scripts, and to polish the manuscript and correct typos and grammar. The idea, method, experimental design, and all research decisions are the authors' own. The authors reviewed and verified all LLM-assisted outputs, and take full responsibility for the content of this paper.

\section*{Acknowledgements}
{
This work was supported by EPSRC Programme Grant Visual AI (EP/T028572/1) and a charitable donation from Adobe to the University of Bristol. 
The authors acknowledge the use of resources provided by the Isambard-AI National AI Research Resource (AIRR). Isambard-AI is operated by the University of Bristol and is funded by the UK Government’s Department for Business, Innovation, Science and Trade (DBIST) via UK Research and Innovation; and the Science and Technology Facilities Council [ST/AIRR/I-A-I/1023].
We acknowledge the usage of GPU Node
hours granted as part of the AIRR Innovator project ``5D Hand-Object Interaction Modelling from In-the-wild Videos'' (Mar 2026--Sep 2026), the AIRR Gateway project ``Unified Multimodal and Multi-Task Learning for Egocentric Scene Understanding'' (Sep 2026--Dec 2026) and UoB Allocation (2025-09-11) ``Real Ego World Models''.
}

{
    \small
    \bibliographystyle{ieeenat_fullname}
    \bibliography{main}
}

\clearpage
\renewcommand{\thepage}{\arabic{page}}

\suppnomainbackrefs

\providecommand{\tbd}[1]{\textcolor{black}{#1}}
\providecommand{\reffont}[1]{\textcolor{gray}{#1}}

\newcommand{\studyshot}[2][\linewidth]{%
  \begin{tikzpicture}
    \node[draw=black!30, line width=0.5pt, rounded corners=3pt, inner sep=3pt]
      {\includegraphics[width=\dimexpr#1-7pt\relax]{#2}};
  \end{tikzpicture}}

\definecolor{promptframe}{HTML}{4B4E9E}
\newcommand{\pf}[1]{\textcolor{promptframe}{$\langle$\textit{#1}$\rangle$}}
\newcommand{\pv}[1]{\textcolor{promptframe}{#1}}  %
\makeatletter
\newcommand{\promptbody}[2]{\sffamily\fontsize{8.5}{11}\selectfont
  \setlength{\smallskipamount}{4.5pt plus 1pt minus 1pt}\lefthyphenmin=62 \righthyphenmin=62
  \sbox\promptbody@box{\parbox[t]{\dimexpr\linewidth-16pt}{\raggedright\vspace{3pt}#2}}%
  \def\promptbody@h{#1}%
  \ifx\promptbody@h\@empty
    \usebox\promptbody@box
  \else
    \promptbody@dim=\dimexpr\ht\promptbody@box+\dp\promptbody@box\relax
    \ifdim\promptbody@dim<#1\relax \promptbody@dim=#1\relax\fi
    \parbox[t][\promptbody@dim][t]{\dimexpr\linewidth-16pt}{\usebox\promptbody@box}%
  \fi}
\newsavebox{\promptbody@box}\newdimen\promptbody@dim
\newcommand{\promptheight}[2]{%
  \sbox0{\promptbody{}{#2}}\global#1=\dimexpr\ht0+\dp0\relax\relax}%
\makeatother
\newcommand{\promptbox}[3][]{%
  \begin{tikzpicture}
    \node[draw=promptframe, line width=0.7pt, rounded corners=4pt,
          fill=white,
          drop shadow={opacity=0.15, shadow xshift=1pt, shadow yshift=-1pt},
          inner xsep=7pt, inner ysep=7pt] (b)
          {\promptbody{#1}{#3}};
    \node[draw=promptframe, line width=0.7pt, fill=white, text=promptframe,
          rounded corners=3pt, inner xsep=5pt, inner ysep=2.5pt,
          font=\sffamily\bfseries\scriptsize, anchor=west, xshift=8pt] at (b.north west) {#2};
  \end{tikzpicture}}
\newlength{\promptH}

\newenvironment{promptfigure}
  {\par\medskip\noindent\begin{minipage}{\textwidth}\centering}
  {\end{minipage}\par\bigskip}

\makeatletter
\newcommand{\promptneedspace}[1]{\par\penalty-100\begingroup
  \setlength{\dimen@}{#1}%
  \vskip\z@\@plus\dimen@\penalty-100\vskip\z@\@plus-\dimen@
  \vskip\dimen@\penalty9999\vskip-\dimen@\penalty9999\endgroup}
\makeatother
 
\supptitleandcontents{1}

\appendix

\section{Showcase Video}
\label{sec:supp_video}
Our results are best viewed in video form, so we provide a showcase video (about 4 minutes) at \url{https://prajwalgatti.github.io/manners/showcase.mp4}.
It contains, in order, (1) an introduction to manner-conditioned generation, (2) qualitative results generated by our method, (3) learnt manner tokens used to condition unseen actions, \ie manner transfer across actions, (4) baseline comparison results, and (5) examples of discovered manners from HD-EPIC.

In (3), we apply the tokens $\mathbf{E}_m$, without further training, to new actions in different scenes, conditioning $\mathcal{G}$ on the opening frames and action prompt $p_a$ of the new action.
The sawing and single-press manners learnt on cutting onions are applied to cutting a mushroom, carrot, tomato and chicken. Similarly, rapid \vs slow stirring learnt in a pan is transferred to mixing dough, batter and food, and shaking learnt on oil bottles to pouring milk.
Each example shows one reference clip next to the generations.

\section{Manner Discovery Details}
\label{sec:supp_discovery}

\subsection{Pipeline visualisation}
\begin{figure*}[t]
\centering
\includegraphics[width=\textwidth]{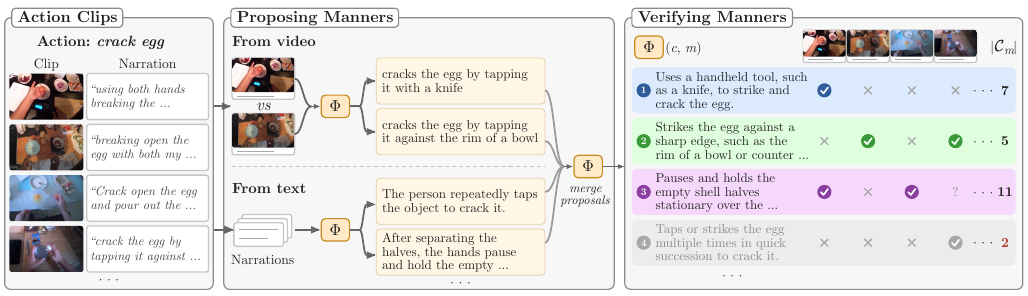}
\caption{\textbf{Manner discovery pipeline.}
\emph{Left:} clips of an action (\textit{crack egg}) $\mathcal{C}_a$ with their narrations.
\emph{Middle:} $\Phi$ proposes manner statements that hold for some clips but not others, from a random pair of clips with their narrations (from video) and from the narrations of a batch of clips (from text). It then merges duplicate and paraphrased statements into candidate manners.
\emph{Right:} $\Phi$ checks each candidate against each clip separately, answering \textit{yes}, \textit{no} or \textit{cannot tell}. A candidate manner $m$ is discarded (grey) if fewer than 5 clips are verified for it, \ie $|\mathcal{C}_m|{<}5$.
Narrations and statements shown are shortened.}
\label{fig:supp_pipeline}
\end{figure*}

Fig.~\ref{fig:supp_pipeline} illustrates the manner discovery pipeline from Sec.~\ref{sec:manner_discovery_pipeline} of the main paper on an example action, \textit{crack egg}. $\Phi$ proposes manner statements by contrasting pairs of clips or from batches of narrations, then merges them into candidate manners. The pipeline then keeps a candidate manner only if sufficient clips are verified to demonstrate this manner. The prompts used by $\Phi$ to propose and verify manners are provided in Sec.~\ref{sec:supp_prompts_discovery}.

\subsection{User study on discovered manners}
\label{sec:supp_discovery_study}
\begin{figure}[t]
\centering
\studyshot{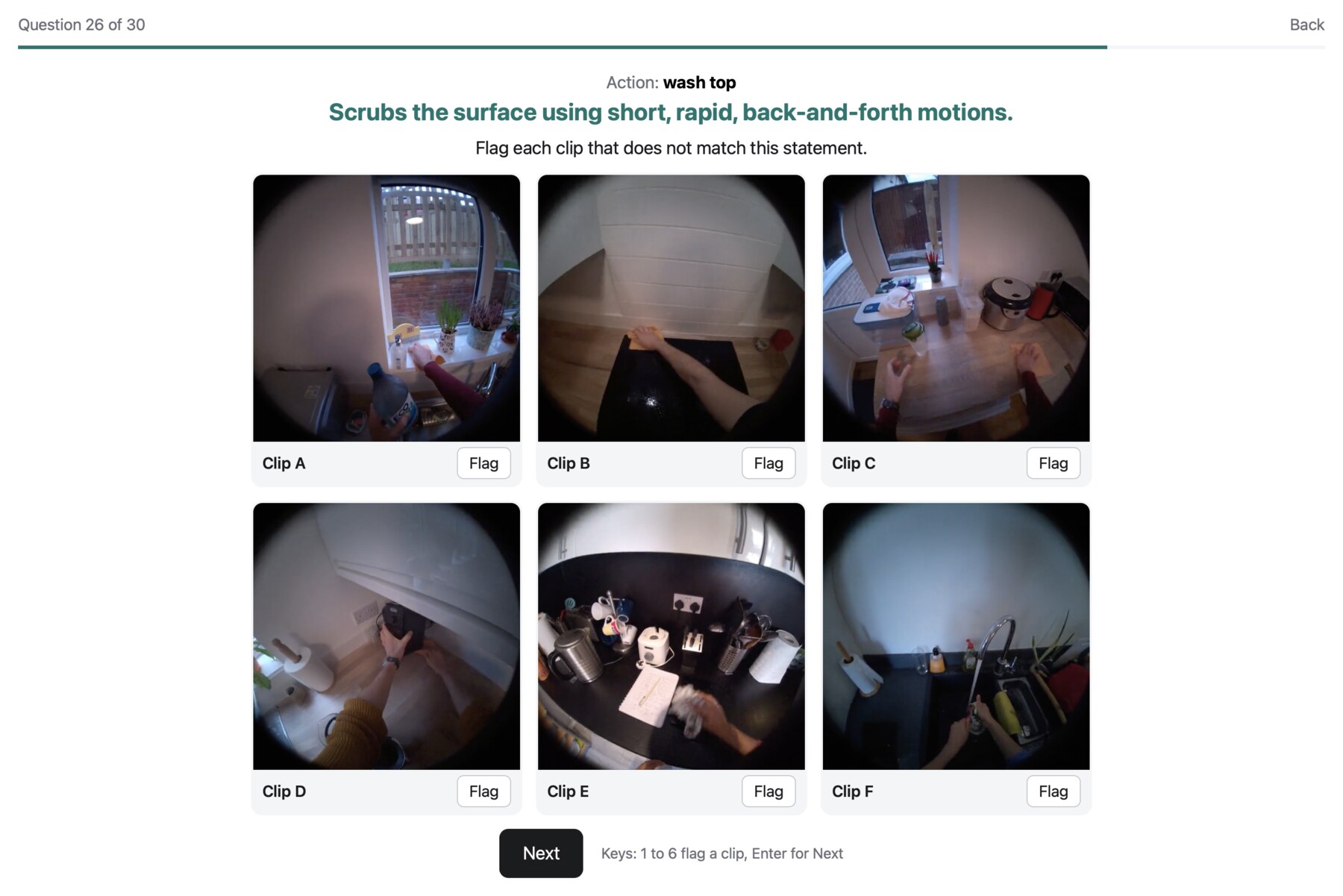}
\caption{\textbf{User study interface for discovered manners.} Users see the action and a manner statement, and flag each clip that does not match it.}
\label{fig:supp_discovery_study}
\end{figure}

We assess whether the verified clips of a manner indeed show it in a user study on 60 of the 610 discovered manners, drawn at random. Each question shows the action label, the manner statement and 6 clips of the action in random order (Fig.~\ref{fig:supp_discovery_study}). Five are automatically verified clips of the manner, by our pipeline, and one is a control negative, a clip of the same action that $\Phi$ rejected for this manner in the \textit{verifying manners} stage. Users flag each clip that does not match the statement, and may flag none. Each of the 8 users answers 30 questions, so each question is answered by 4 users. Across all ratings, users accept, \ie do not flag, 91.8\% of verified clips but only 6.7\% of the control negatives.

\section{Additional Implementation Details}
\label{sec:supp_impl}

\paragraphcustom{Manner inversion.}
Every prompt starts with ``\emph{Egocentric kitchen footage, first-person view}'', followed by the action prompt $p_a$ (\eg~``\emph{The person cracks an egg.}'') and the $K{=}7$ embeddings of $\mathbf{E}_m$, initialised from the tokens of ``\emph{The hand moves in a specific way}''. The unrelated-prompt initialisation in Tab.~\ref{tab:abl_k} instead uses ``\emph{A boy is playing basketball at noon}''. Each iteration draws one reference clip and one noise level from $q$ at random. AdamW runs without weight decay, with 50 warm-up iterations and a cosine schedule. We tune $K$, the learning rate, the number of iterations and $\lambda$ on 4 held-out manners outside the benchmark. All methods share the same 3 seeds.

\begin{figure}[t]
\centering
\includegraphics[width=0.95\linewidth]{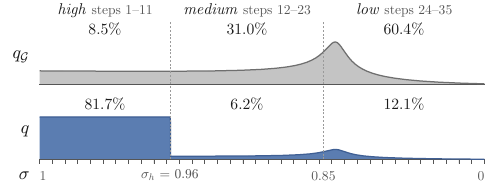}
\caption{\textbf{Noise distributions for training.} Density of $\sigma$ under the default $q_\mathcal{G}$ of $\mathcal{G}$ (top) and our $q$ with $\lambda{=}0.2$ (bottom), each on its own scale. The horizontal axis is spaced by the 35 sampling steps (ticks), and percentages give the share of draws in each range. $q$ moves most draws to the \textit{high} range while keeping some at all noise levels.}
\label{fig:supp_noise}
\end{figure}

\paragraphcustom{Noise distribution ($q$).} Fig.~\ref{fig:supp_noise} compares $q_\mathcal{G}$, the default noise distribution used to train $\mathcal{G}$, with our $q$ (defined in Eq.~\ref{eq:noise}). As is common for rectified flow models~\cite{esser2024scaling}, the sampler of $\mathcal{G}$ shifts its steps towards high noise. The \textit{high} range (steps 1--11, $\sigma \geq \sigma_h$) thus spans only 4\% of the $\sigma$ axis, and \textit{medium} (steps 12--23) and \textit{low} (steps 24--35) meet at $\sigma = 0.85$. We therefore space the horizontal axis by sampling steps. We observe $q_\mathcal{G}$ peaks just below $\sigma = 0.85$ and place only 8.5\% of its draws in the \textit{high} range, which $q$ raises to 81.7\%.

\section{Benchmark}
\label{sec:supp_benchmark}
The 10 benchmark actions are among the 50 selected HD-EPIC actions (Sec.~\ref{sec:manner_discovery_pipeline}).
We choose them before running any generation, so that their manners cover diverse aspects of execution. For each action, we pick three contrasting manners that share few verified clips, so that their clips rarely overlap, and that each have verified clips from at least three participants. The 53 test clips (5--6 per action) are drawn from all clips of the action, $\mathcal{C}_a$, so they need not show any of its three manners. They come from participants, and therefore kitchens, not seen in the action's reference clips. $V_\text{in}$ is the first 5 frames of a test clip, and we manually verify that these neither reveal a manner nor rule one out. The ablation studies use the 15 manners of 5 actions: \textit{cut onion}, \textit{cut potato}, \textit{dry hand}, \textit{fold towel} and \textit{pour oil}. Tab.~\ref{tab:benchmark} lists the 30 benchmark manners by action, each given by its discovered statement and tagged with its aspect of execution.

\begin{table*}[t]
\centering
\footnotesize
\renewcommand{\arraystretch}{1.12}
\begin{tabular}{@{}l@{\hspace{6pt}}c@{\hspace{10pt}}l@{\hspace{12pt}}l@{}}
\toprule
Action & \#\,Test & Aspect & Manner statement \\
\midrule
\textbf{crack egg} & 5 & \aspect{tool}~Tool & Strikes the stationary egg with a handheld tool, such as a knife, to crack it. \\
 &  & \aspect{contact}~Contact point & Strikes the egg against a flat surface, such as a countertop, to crack it. \\
 &  & \aspect{contact}~Contact point & Strikes the egg against a narrow edge, such as the rim of a bowl, to crack it. \\
\addlinespace[4pt]
\textbf{cut garlic} & 6 & \aspect{placement}~Placement & Cuts the garlic while holding it suspended in the air. \\
 &  & \aspect{timing}~Timing & Makes rapid, repeated chopping motions. \\
 &  & \aspect{grasp}~Grasp & Rests the non-dominant hand on the top spine of the knife blade to stabilise it or act as a pivot. \\
\addlinespace[4pt]
\textbf{cut onion} & 6 & \aspect{motion}~Motion & Cuts through the onion using a back-and-forth sawing motion. \\
 &  & \aspect{motion}~Motion & Executes a single, continuous downward press to cut the onion, without sawing or repeated chopping. \\
 &  & \aspect{timing}~Timing & Performs multiple rapid, repeated chopping strokes with the knife. \\
\addlinespace[4pt]
\textbf{cut potato} & 5 & \aspect{motion}~Motion & Moves the knife in a back-and-forth sawing motion to cut through the potato. \\
 &  & \aspect{timing}~Timing & Executes rapid, repeated up-and-down chopping strokes with the knife. \\
 &  & \aspect{motion}~Motion & Cuts the potato using a single, continuous downward slice or press per piece, without back-and-forth sawing. \\
\addlinespace[4pt]
\textbf{dry hand} & 5 & \aspect{placement}~Placement & Dries the hands on a towel that remains hanging from a fixture without removing it. \\
 &  & \aspect{placement}~Placement & Holds the towel freely in the air, unattached to any surface, while drying the hands. \\
 &  & \aspect{placement}~Placement & Dries the hands by rubbing them flat against a towel resting on a surface, without picking it up. \\
\addlinespace[4pt]
\textbf{fold towel} & 5 & \aspect{placement}~Placement & Folds the towel entirely in mid-air, without resting it on a surface. \\
 &  & \aspect{placement}~Placement & Folds the towel while it rests flat on a surface. \\
 &  & \aspect{placement}~Placement & Begins folding the towel while holding it midair, then lays it flat on a surface to finish. \\
\addlinespace[4pt]
\textbf{mix pan} & 6 & \aspect{timing}~Timing & The camera-wearer stirs the contents using rapid, continuous circular motions. \\
 &  & \aspect{timing}~Timing & The camera-wearer stirs the contents using slow, deliberate circular motions. \\
 &  & \aspect{motion}~Motion & The stirring motion consists of straight, back-and-forth strokes. \\
\addlinespace[4pt]
\textbf{peel onion} & 5 & \aspect{hands}~Hand usage & Holds the onion in the left hand and peels with the right hand. \\
 &  & \aspect{hands}~Hand usage & Holds the onion in the right hand and peels with the left hand. \\
 &  & \aspect{tool}~Tool & Uses a knife to assist in peeling the onion. \\
\addlinespace[4pt]
\textbf{pour oil} & 5 & \aspect{motion}~Motion & Moves the pouring container in a continuous circular motion over the target to distribute the oil. \\
 &  & \aspect{motion}~Motion & Moves the pouring container by shaking it up and down to pour and distribute the oil. \\
 &  & \aspect{tool}~Tool & Pours the oil into a spoon held steady by the non-pouring hand. \\
\addlinespace[4pt]
\textbf{squeeze lemon} & 5 & \aspect{tool}~Tool & Squeezes the lemon directly with their bare hand, without the aid of any juicing tool. \\
 &  & \aspect{tool}~Tool & Extracts juice by pressing and twisting the lemon back and forth on a citrus juicer cone. \\
 &  & \aspect{tool}~Tool & Holds a spoon directly underneath the lemon to catch the falling juice or seeds. \\
\bottomrule
\end{tabular}
\caption{\textbf{Benchmark actions and manners.} The 30 manners (10 actions, 3 manners from each), given by their discovered statements, with the aspect of execution each manner is tagged with. \#\,Test: Number of test clips of the action, shared by its three manners (53 in total).}
\label{tab:benchmark}
\end{table*}

\section{Baseline Details}
\label{sec:supp_baselines}

\paragraphcustom{Single-video motion transfer.} These baselines reproduce the motion of a single reference clip. MotionInversion~\cite{motioninversion} learns per-frame embeddings that modulate the temporal attention of a text-to-video model. FlexiAct~\cite{flexiact} animates a given image with a learnt motion extractor. EgoACT~\cite{ma2026decoupling} transfers actions in egocentric video by editing the denoising process. As each takes a single reference, we run each method once per reference clip and average metrics over the $N$ runs.

\paragraphcustom{Multi-video motion transfer.} These baselines jointly learn from the $N$ reference clips. LAMP~\cite{wu2024lamp} tunes a text-to-image model to learn their shared motion pattern, while MotionDirector~\cite{motiondirector} and FLASH~\cite{li2026learning} tune adapters or dedicated modules of a video generator.

Methods in both groups use their released generators, as they are architecture-specific and non-trivial to adapt to $\mathcal{G}$. MotionInversion, EgoACT and MotionDirector cannot take $V_\text{in}$, so their scene consistency is expected to be at chance.

\paragraphcustom{Inversion.} These baselines learn text tokens $\mathbf{E}_m$ from the $N$ reference clips. Textual Inversion~\cite{textualinversion} optimises $\mathbf{E}_m$ directly, and NeTI~\cite{alaluf2023neural} adds capacity with a small network that maps the noise level and text layer of $\mathcal{G}$ to $\mathbf{E}_m$. For fairness, both use the same $\mathcal{G}$, the same initialisation of $\mathbf{E}_m$ and the same action prompt $p_a$ as our method.

\paragraphcustom{Text prompting.} In Tab.~\ref{tab:text-baselines} of the main paper, \emph{None ($p_a$ only)} prompts $\mathcal{G}$ with $p_a$ alone. The text-conditioned baselines append ``\emph{The action is performed in the following manner:}'' to $p_a$, followed by a description of the manner. In \emph{Text condition (Ref.\ clips captioned by $\Phi$)}, the description is a caption that $\Phi$ writes from the $N{=}5$ reference clips with the prompt in Fig.~\ref{fig:supp_prompt_caption}, used as given even where it misses the manner. In \emph{Text condition (discovered statement)}, it is the discovered manner statement. This is privileged information beyond the 5 reference clips, as $\Phi$ found the statement by contrasting many clips of the action, and the judge is given the same statement.

\begin{figure*}[t]
\centering
\begin{subfigure}[t]{0.485\textwidth}
\studyshot{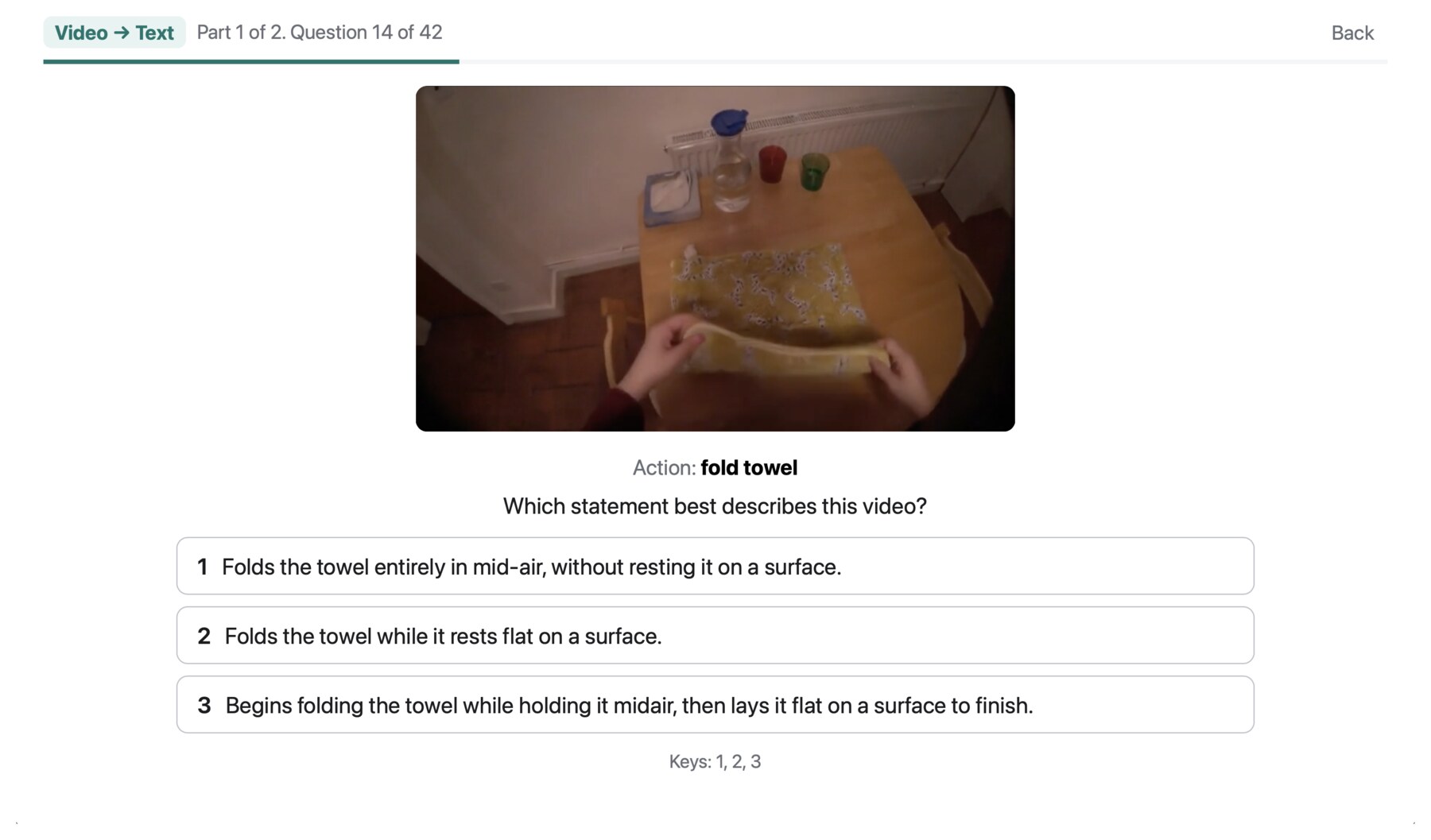}
\caption{Video $\rightarrow$ text task}
\end{subfigure}\hfill
\begin{subfigure}[t]{0.485\textwidth}
\studyshot{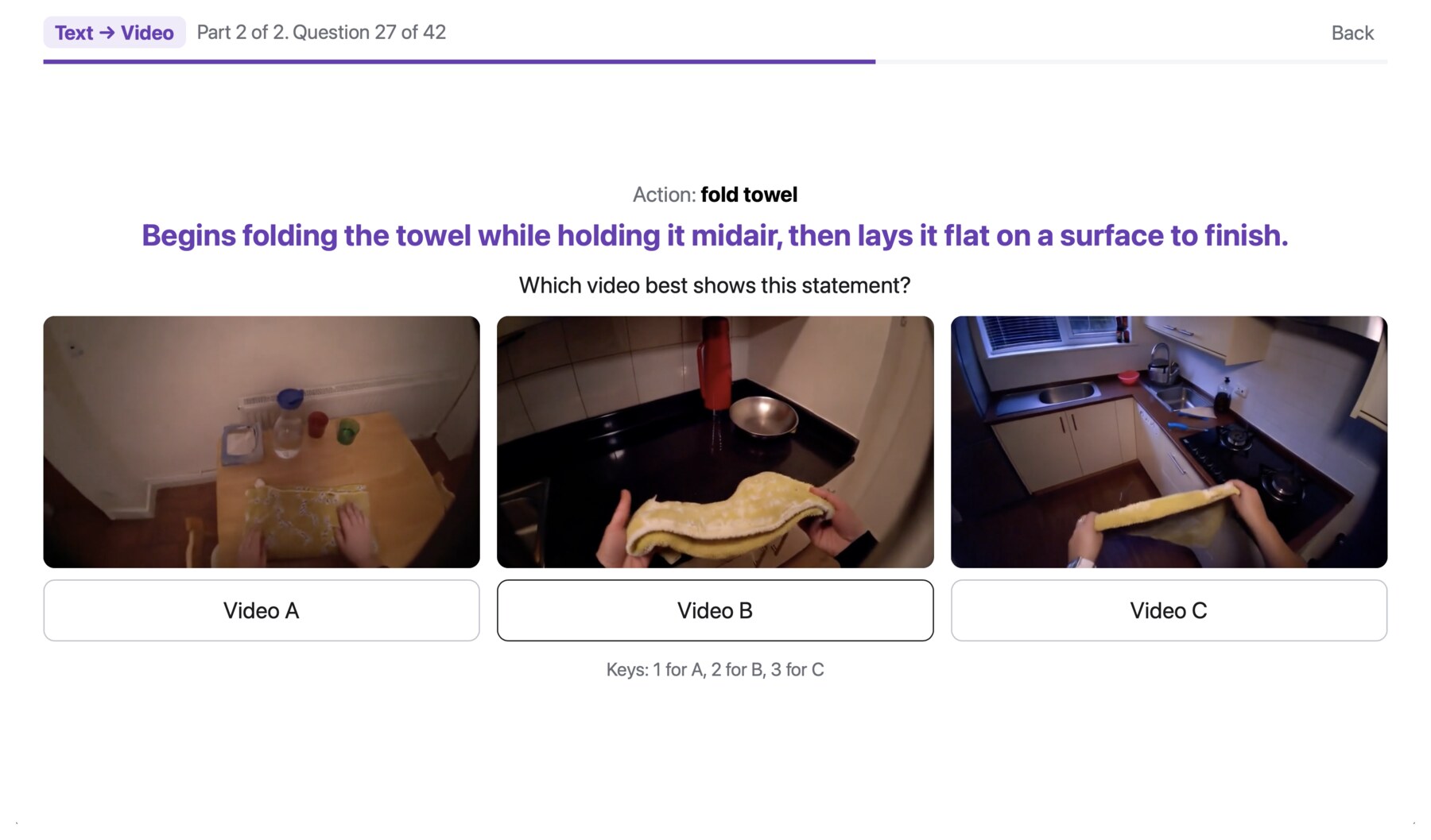}
\caption{Text $\rightarrow$ video task}
\end{subfigure}
\caption{\textbf{User study interface for judge validation.} Users answer the same two questions as the MLLM judge (Fig.~\ref{fig:supp_judge_prompts}): (a) which statement best describes a video, and (b) which of three videos best shows a statement.}
\label{fig:supp_judge_study}
\end{figure*}

\section{Evaluation Metric Details}
\label{sec:supp_metrics}

\subsection{Manner accuracy}
\label{sec:supp_metrics_manner}
The MLLM judge answers each V$\rightarrow$T and T$\rightarrow$V question explained in Sec.~\ref{subsec:evaluation} in a separate call, with the prompts in Sec.~\ref{sec:supp_prompts_judge}, and returns its choice. The order of the options rotates, so the correct answer is at a different position in each call of a set. For the real reference clips, a set takes one reference clip of each manner.

\paragraphcustom{Choice of judge.} We compare our judge with four MLLMs strong in video understanding, Gemini 3.1 Pro~\cite{gemini31pro}, Claude Opus 5.5~\cite{anthropic2026opus55}, and the open-weight Qwen3-VL~\cite{bai2025qwen3} and Molmo2~\cite{molmo2} (Tab.~\ref{tab:judges}). All judges receive the same prompts and clips, except that Claude Opus 5.5, which takes no video, receives 16 frames per clip labelled by clip and timestamp, and Molmo2, which takes one video per prompt, receives the three clips of a T$\rightarrow$V question joined into one. In the judge-validation user study (Sec.~\ref{subsec:results}), Gemini 4 Argon agrees best with users ($\kappa{=}0.63$, against $0.71$ between users), and the order of agreement matches the order of accuracy on the real reference clips. Gemini 3.1 Pro, which verified these clips as $\Phi$ and could thus favour them, still ranks fourth. We therefore use Gemini 4 Argon, which measures manners best. Under every judge, real clips score highest, followed by our method and then FLASH~\cite{li2026learning}.

\begin{table}[t]
\centering
\footnotesize
\setlength{\tabcolsep}{2.5pt}
\begin{tabular}{@{}lcccc@{}}
\toprule
 & $\kappa$ with & \multicolumn{3}{c}{Manner Acc.\,$\uparrow$} \\
\cmidrule(l){3-5}
MLLM Judge & users\,$\uparrow$ & FLASH~\cite{li2026learning} & Ours & \reffont{Real ref. clips} \\
\midrule
Gemini 4 Argon~\cite{gemini4argon} (\textbf{ours}) & \textbf{0.63} & \textbf{0.44} & \textbf{0.56} & \textbf{\reffont{0.77}} \\
Claude Opus 5.5~\cite{anthropic2026opus55} & 0.49 & 0.33 & 0.52 & \reffont{0.65} \\
Qwen3-VL~\cite{bai2025qwen3} & 0.46 & 0.26 & 0.47 & \reffont{0.57} \\
Gemini 3.1 Pro~\cite{gemini31pro} & 0.39 & 0.26 & 0.43 & \reffont{0.49} \\
Molmo2~\cite{molmo2} & 0.22 & 0.16 & 0.26 & \reffont{0.32} \\
\midrule
\reffont{Users with each other} & \reffont{0.71} & \reffont{--} & \reffont{--} & \reffont{--} \\
\bottomrule
\end{tabular}
\caption{\textbf{Comparison of MLLM judges.} Agreement with users (Cohen's $\kappa$) in the judge-validation user study, and manner accuracy of the strongest baseline, our method and the real reference clips under each judge. Accuracy on real reference clips shows what each judge can resolve. Grey text indicates references.}
\label{tab:judges}
\end{table}

\subsection{Scene consistency and realism}
\label{sec:supp_metrics_scene}
For scene consistency, we embed the last frame of each generation with DINOv2-giant~\cite{oquab2024dinov} at $448{\times}252$, as the mean of its last-layer patch tokens, and retrieve its nearest gallery frame by cosine similarity. The 100 gallery frames of each participant (scene) in HD-EPIC are taken from the middle of annotated actions, at least 30\,s from any benchmark clip, so that none shows the scene of a test clip itself. Real reference clips reach 0.95 rather than 1, as some last frames are close-ups that do not show the kitchen.

For realism, we compute FVD~\cite{unterthiner2019fvd} on I3D features of frames resized to $224{\times}224$. As the first 5 generated frames copy $V_\text{in}$, we take 16 frames at 6\,fps that end at the last frame. The real set has 950 HD-EPIC clips of the 50 actions of Sec.~\ref{sec:manner_discovery_pipeline}, from the test kitchens in the same proportions as the test clips and at least 30\,s from any benchmark clip. Each method generates 477 videos, one per test clip, manner and seed. In ablations, with fewer videos than feature dimensions (400-d), FVD is biased upwards, so its values are not comparable with those on the full benchmark.

\section{User Studies on Generated Videos}
\label{sec:supp_user_studies}
We detail the two user studies of Sec.~\ref{subsec:results}.

\subsection{Judge validation}
\label{sec:supp_judge_study}
This study validates the MLLM judge of our manner accuracy metric (Sec.~\ref{sec:supp_metrics_manner}). Users answer the judge's two questions on all 159 benchmark generations of our method from one seed. The users pick the manner statement that matches a given video in V$\rightarrow$T and the video that matches a given manner statement in T$\rightarrow$V (interface shown in Fig.~\ref{fig:supp_judge_study}). They see the same statements and videos as the judge does. We split the 318 questions into 7 batches, each with at most one test clip per action, and each batch is answered by at least 3 of the 10 users. Users agree with the judge (Cohen's $\kappa{=}0.63$, mean pairwise) nearly as well as with each other ($\kappa{=}0.71$). Sec.~\ref{sec:supp_metrics_manner} compares this agreement for other MLLM judges.

\subsection{Manner preference}
\label{sec:supp_preference_study}
\begin{figure}[t]
\centering
\studyshot{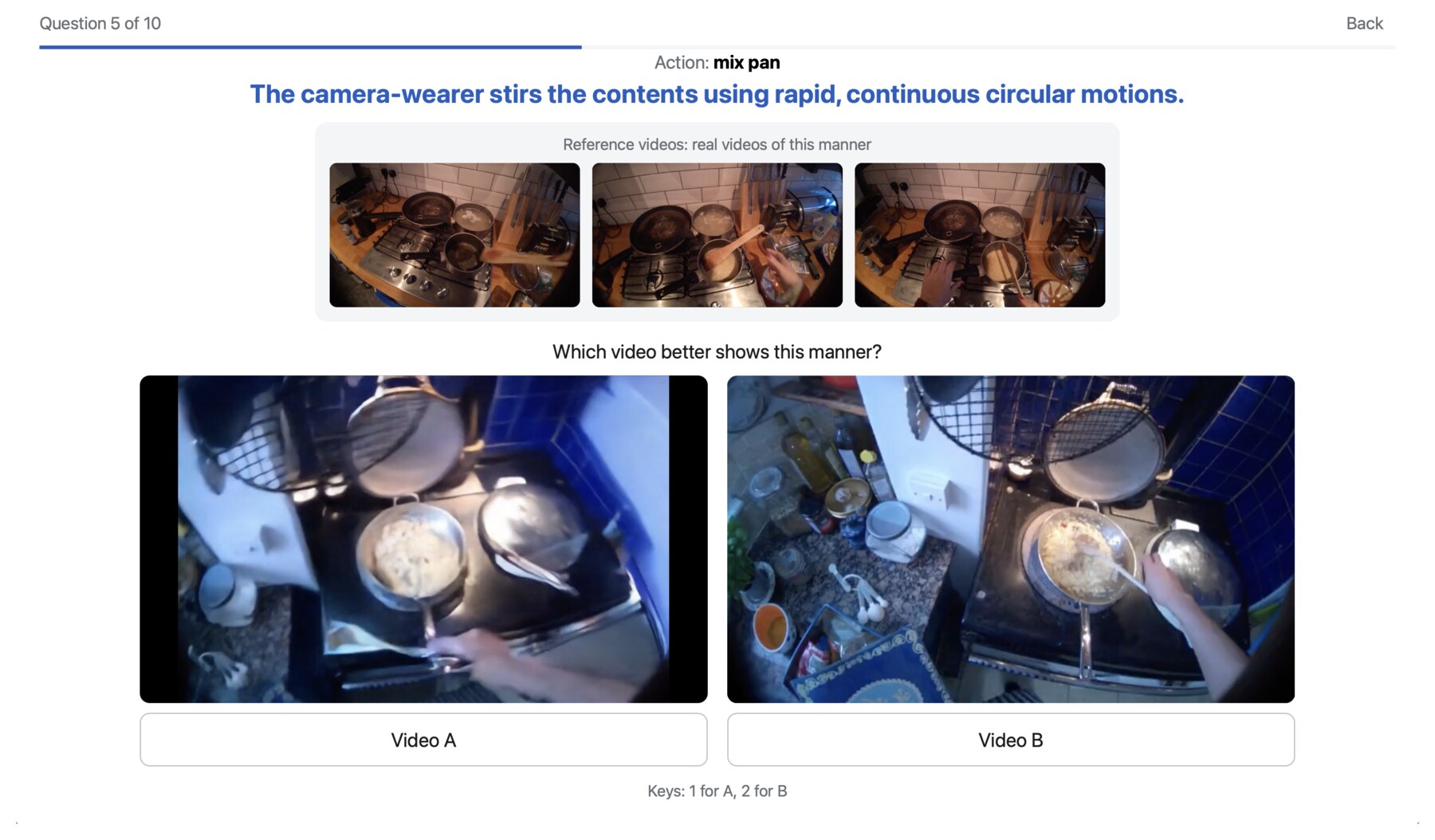}
\caption{\textbf{User study interface for manner preference.} Users see the manner statement and three of its reference clips, and pick which of two videos better shows the manner.}
\label{fig:supp_preference_study}
\end{figure}

This study compares methods by user preference. Users see the action, the manner statement and three of its reference clips, and pick which of two generated videos better shows the manner (interface shown in Fig.~\ref{fig:supp_preference_study}). One video is from our method and the other from FLASH~\cite{li2026learning}, FlexiAct~\cite{flexiact}, Textual Inversion~\cite{textualinversion} or a real clip of the manner, in random order. Each of the 30 benchmark manners is paired with each of the four, and the two generations share $V_\text{in}$ and seed. We split the 120 pairs into batches of 10, each answered by at least 3 of the 10 users, for a total of 360 answers. Ours is preferred over FLASH, FlexiAct, and Textual Inversion in 81.1\%, 88.9\%, and 92.2\% of cases (50\% is parity), and is chosen over a real clip in 37.8\%.

\section{Additional Analyses}
\label{sec:supp_results}

\subsection{Manner accuracy by aspect}
\label{sec:supp_aspects}
Tab.~\ref{tab:aspect} breaks down the manner accuracy of our method in Tab.~\ref{tab:main} of the main paper (0.56) by manner aspect. Our method is most accurate for manners that concern the usage of hands or tools, reaching 0.80 on tool. It is far less accurate for timing (0.28) and motion, where the manner lies in how the action unfolds over time. However, the judge also struggles with these two aspects on the real reference clips, which are verified to show the manner yet reach only 0.44 on timing. The lower scores may therefore partly reflect the limit of what the judge can measure.

\begin{table}[t]
\centering
\footnotesize
\setlength{\tabcolsep}{3pt}
\begin{tabular}{@{}lccc@{}}
\toprule
Manner aspect & \# manners & Ours & \reffont{Real ref. clips} \\
\midrule
\aspect{hands}~Hand usage     & 2 & 1.00 & \reffont{1.00} \\
\aspect{tool}~Tool            & 6 & 0.80 & \reffont{1.00} \\
\aspect{placement}~Placement  & 7 & 0.69 & \reffont{0.97} \\
\aspect{contact}~Contact point & 2 & 0.63 & \reffont{1.00} \\
\aspect{motion}~Motion        & 7 & 0.36 & \reffont{0.57} \\
\aspect{grasp}~Grasp          & 1 & 0.33 & \reffont{0.20} \\
\aspect{timing}~Timing        & 5 & 0.28 & \reffont{0.44} \\
\midrule
All                           & 30 & 0.56 & \reffont{0.77} \\
\bottomrule
\end{tabular}
\caption{\textbf{Manner accuracy by aspect.} Benchmark manners grouped by the aspect along which they contrast, sorted by our accuracy. Grey column is a reference. Averaged over 3 seeds.}
\label{tab:aspect}
\end{table}

\begin{table}[t]
\centering
\small
\setlength{\tabcolsep}{6pt}
\begin{tabular}{@{}lcccc@{}}
\toprule
       & Learnt & Manner            & Scene              &                    \\
Method & params & Acc.\,$\uparrow$  & Cons.\,$\uparrow$  & FVD\,$\downarrow$  \\
\midrule
LoRA on $\mathcal{G}$~\cite{hu2022lora} & 7.7M & 0.60 & \color{red}{0.52} & 471.7 \\
\textbf{Ours} ($\mathbf{E}_m$) & 28.7K & 0.56 & 0.93 & 550.1 \\
\bottomrule
\end{tabular}
\caption{\textbf{Comparison with LoRA fine-tuning of $\mathcal{G}$.} Both are learnt per manner from the same reference clips. LoRA overfits to them, copying their scene, which biases its manner accuracy and FVD. Ours keeps the scene with far fewer learnt parameters. Evaluated on the full benchmark, averaged over 3 seeds.}
\label{tab:lora}
\end{table}

\begin{figure}[t]
\centering
\includegraphics[width=\linewidth]{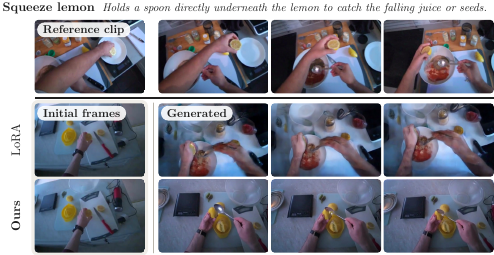}
\caption{\textbf{Comparison with LoRA} on the action \textit{squeeze lemon} (manner statement on top), from the same initial frames. LoRA leaves the initial scene and reproduces that of a reference clip (top row, one of five). Ours performs the manner in the given scene.}
\label{fig:supp_lora}
\end{figure}

\subsection{Comparison with LoRA fine-tuning}
\label{sec:supp_lora}

Instead of learning token embeddings on a frozen $\mathcal{G}$, one can fine-tune $\mathcal{G}$ with low-rank adapters (LoRA)~\cite{hu2022lora}. Tab.~\ref{tab:lora} compares the two. For each manner, we train a LoRA of rank $r{=}16$ on the query, key, value and output projections of every attention layer in the video branch, using the same reference clips, $p_a$, opening frames and objective as ours. Rank and learning rate are selected on the same held-out manners.

We find that LoRA overfits to the reference clips. In nearly half of its generations, the video leaves $V_\text{in}$ and copies the scene of a reference clip (Fig.~\ref{fig:supp_lora}), so its scene consistency falls to 0.52 against our 0.93. A copied clip shows the manner and resembles real footage, which biases the manner accuracy and FVD of LoRA in its favour. Ours keeps the scene that the task requires, learns far fewer parameters and leaves $\mathcal{G}$ unchanged.

\subsection{High-noise threshold}
\label{sec:supp_noise_ablations}
The high range $\sigma \geq \sigma_h$ covers the first 11 of the 35 sampling steps (Sec.~\ref{sec:gen-highnoise} of the main paper). Tab.~\ref{tab:supp_sigma} varies $\sigma_h$ in both training (Eq.~\ref{eq:noise}) and inference (Eq.~\ref{eq:read}). Manner accuracy and scene consistency peak at $\sigma_h{=}0.96$ and $0.92$, and drop for a narrower or wider range.
A narrow range restricts the ability of the tokens to learn the manner, while a wide range is more likely to let them also learn other scene-specific details.

\begin{table}[t]
\centering
\small
\setlength{\tabcolsep}{6pt}
\begin{tabular}{@{}lcccc@{}}
\toprule
High-noise &  & Manner & Scene & \\
threshold & Steps & Acc.\,$\uparrow$ & Cons.\,$\uparrow$ & FVD\,$\downarrow$ \\
\midrule
$\sigma_h{=}0.99$ & 3 & 0.30 & 0.79 & 523.7 \\
$\sigma_h{=}0.98$ & 6 & 0.32 & 0.80 & \textbf{476.4} \\
$\sigma_h{=}0.96$ (\textbf{ours}) & 11 & \textbf{0.47} & \textbf{0.87} & 483.5 \\
$\sigma_h{=}0.92$ & 17 & 0.42 & \textbf{0.87} & 537.4 \\
$\sigma_h{=}0.85$ & 23 & 0.32 & 0.81 & 518.1 \\
\bottomrule
\end{tabular}
\caption{\textbf{High-noise threshold $\sigma_h$.} $\mathbf{E}_m$ is trained mostly, and used only, at $\sigma \geq \sigma_h$. Steps counts the sampling steps (of 35) in this range. Subset of 5 actions, averaged over 3 seeds.}
\label{tab:supp_sigma}
\end{table}

\subsection{Comparison with more baselines}
\label{sec:supp_more_baselines}
\begin{figure}[t]
\centering
\includegraphics[width=\linewidth]{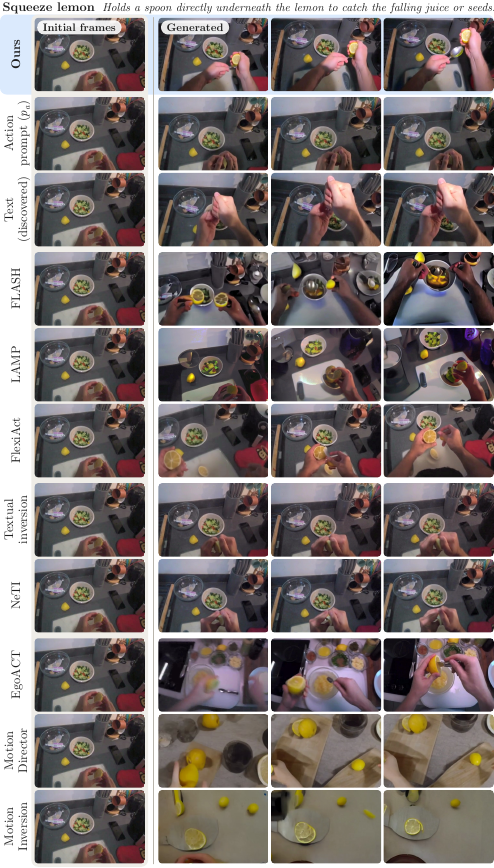}
\caption{\textbf{Comparison with more baselines} on the action \textit{squeeze lemon} while \textit{holding a spoon underneath} (full manner statement on top), from the same initial frames. Action prompt and Text (discovered) are the \emph{None ($p_a$ only)} and \emph{Text condition (discovered statement)} baselines of Tab.~\ref{tab:text-baselines}.}
\label{fig:supp_baselines}
\end{figure}

Fig.~\ref{fig:supp_baselines} extends Fig.~\ref{fig:qualitative-results-baselines} to the remaining baselines, on the same manner and initial frames. 
For space reasons, we restrict Fig.~\ref{fig:qualitative-results-baselines} to the stronger baselines in the main paper.
MotionInversion, EgoACT and MotionDirector are not conditioned on $V_\text{in}$ and generate a different scene. LAMP, FlexiAct and FLASH start from $V_\text{in}$ but drift from it. The action prompt, the discovered statement, Textual Inversion and NeTI keep the scene but do not show the spoon. Only ours generates a video where the person holds a spoon underneath the lemon.

\onecolumn
\raggedbottom
\section{Prompts}
\label{sec:supp_prompts}
We give every prompt exactly as sent. \pf{x} marks a field filled in per call.

\subsection{Manner discovery}
\label{sec:supp_prompts_discovery}
$\Phi$ proposes manners from a random pair of clips (Fig.~\ref{fig:supp_prompt_propose}) and from the narrations of a random batch of clips (Fig.~\ref{fig:supp_prompt_propose_text}), and verifies each candidate on each clip (Fig.~\ref{fig:supp_prompt_verify}). Merging and aspect tagging use short prompts, in which $\Phi$ merges statements that describe the same way of executing the action into one candidate manner, and tags each discovered manner with one of the aspects listed in the proposing prompts.

\providecommand{\aspectlist}{%
1. tool usage (bare hand vs tool, which tool) - only if it changes the execution\\
2. hand usage (which hand(s), one or both, what the other hand does)\\
3. grasp (finger placement, how the object or tool is held)\\
4. object contact point (where on the object or surface contact is made)\\
5. object placement (where the object is during the action, e.g. held in the air, resting on a surface, over or inside a container)\\
6. motion (spatial path and technique, e.g. circular vs straight, direction, force, tap-on-rim vs squeeze-crack)\\
7. timing (speed, smoothness, repetitions, pauses)\\
8. any other visible execution difference}

\begin{promptfigure}
\centering
\promptbox{Proposing manners (from video)}{%
You will see two short egocentric kitchen clips, A then B, both labelled with the action ``\pf{action}''. Each is recorded by head-mounted glasses worn by the camera-wearer performing the action; the two clips are sampled at random from clips of this action, so they may come from the same or different recordings and camera-wearers. Narration A: ``\pf{narration A}''. Narration B: ``\pf{narration B}''. \par\smallskip
Use the narrations to understand what each clip shows and to avoid misreading the video, but report only differences that are visible in the video.\par\smallskip
Compare HOW the action is executed and report the differences as MANNER STATEMENTS. Examine one aspect at a time:\\
\aspectlist\par\smallskip
Each manner statement must:\\
- be a standalone sentence about how the camera-wearer executes ``\pf{action}'', checkable by watching ONE clip on its own. No comparatives: write ``makes quick repeated strokes'', never ``is faster than the other clip''\\
- describe an execution CHOICE: the camera-wearer could have achieved the same immediate outcome another way, and another person could reproduce it in a different kitchen. Exclude differences forced by the scene, arising from the camera-wearer's traits or proficiency, irrelevant to the action (e.g. the colour of the knife used, or dictated by the goal or recipe (e.g. how much is poured)\\
- be clearly true for one clip and clearly false for the other, judged from the pixels alone, not inferred from context.\\
If clip A does it one way and clip B another way, write two statements: one for each way.\par\smallskip
Rules: report only differences you can actually SEE in the pixels. An empty list is a valid answer. If a clip does not really show the action, skip it.\par\smallskip
Return JSON:\\
{\ttfamily \{"skip": null or "A"/"B"/"both", "skip\_reason": null or "...",\\
\ "statements": [\{"statement": "...", "a": "yes"/"no", "b": "yes"/"no"\}]\}}}
\captionof{figure}{\textbf{Prompt for proposing manners from video}, comparing a random pair of clips of the action.}
\label{fig:supp_prompt_propose}
\end{promptfigure}

\providecommand{\aspectlist}{%
1. tool usage (bare hand vs tool, which tool) - only if it changes the execution\\
2. hand usage (which hand(s), one or both, what the other hand does)\\
3. grasp (finger placement, how the object or tool is held)\\
4. object contact point (where on the object or surface contact is made)\\
5. object placement (where the object is during the action, e.g. held in the air, resting on a surface, over or inside a container)\\
6. motion (spatial path and technique, e.g. circular vs straight, direction, force, tap-on-rim vs squeeze-crack)\\
7. timing (speed, smoothness, repetitions, pauses)\\
8. any other visible execution difference}

\begin{promptfigure}
\centering
\promptbox{Proposing manners (from text)}{%
Below are the narrations of \pf{n} short egocentric kitchen clips, all labelled with the action ``\pf{action}''. Each clip is recorded by head-mounted glasses worn by the camera-wearer performing the action; the clips are sampled at random from clips of this action, so they may come from the same or different recordings and camera-wearers. You will not see the videos; treat each narration as authoritative for what happens, which hand, and which objects.\par\smallskip
Compare HOW the action is executed across the clips and report the differences as MANNER STATEMENTS. Examine one aspect at a time:\\
\aspectlist\par\smallskip
Each manner statement must:\\
- be a short standalone sentence about how the camera-wearer executes ``\pf{action}'', checkable by watching ONE clip on its own. No comparatives: write ``makes quick repeated strokes'', never ``is faster than the other clips''\\
- describe an execution CHOICE: the camera-wearer could have achieved the same immediate outcome another way, and another person could reproduce it in a different kitchen. Exclude differences forced by the scene, arising from the camera-wearer's traits or proficiency (e.g. a fumbled vs clean grasp), irrelevant to the action (e.g. the colour of a knife, food/container identity), or dictated by the goal or recipe (e.g. how much is poured)\\
- be clearly true for some clips and clearly false for others, as stated in their narrations.\\
If clips do it in different ways, write one statement for each way. Prefer ways that several clips share.\par\smallskip
Rules: report only differences the narrations actually state. An empty list is a valid answer; give at most 15 statements.\par\smallskip
For each statement, cite clip ids: yes\_ids for narrations that clearly support it, no\_ids for narrations that clearly show an incompatible way of doing the action. Leave a clip uncited if its narration does not settle it; no mention is not a ``no''.\par\smallskip
Return JSON:
{\ttfamily \{"statements": [\{"statement": "...", "yes\_ids": [...], "no\_ids": [...]\}]\}}\par\smallskip
Clips: \pf{narrations}}
\captionof{figure}{\textbf{Prompt for proposing manners from text}, reading the narrations of a random batch of \pf{n}${}=40$ clips.}
\label{fig:supp_prompt_propose_text}
\end{promptfigure}

\begin{promptfigure}
\centering
\promptbox{Verifying manners}{%
You will see one short egocentric kitchen clip labelled with the action ``\pf{action}'', recorded by head-mounted glasses worn by the camera-wearer performing the action. The clip is narrated as: ``\pf{narration}''.\par\smallskip
Manner statement: ``\pf{statement}''\par\smallskip
Use the narration to understand what the clip shows and to avoid misreading the video, but judge the statement on what is visible in the video.\par\smallskip
Answer whether the clip shows the action executed as the manner statement describes.\par\smallskip
Rules: answer ``yes'' only when the manner is clearly visible in the video. Answer ``no'' when the video clearly shows the action executed in a way incompatible with the statement. Answer ``cannot\_tell'' when the relevant hand/object is occluded or out of frame, or when you would have to guess. Do not infer the manner from context, from the narration alone, or from what people usually do.\par\smallskip
Return JSON:\\
{\ttfamily \{"answer": "yes"|"no"|"cannot\_tell"\}}}
\captionof{figure}{\textbf{Prompt for verifying manners}, asked for each clip of the action and each candidate manner.}
\label{fig:supp_prompt_verify}
\end{promptfigure}

\promptneedspace{0.45\textheight}
\subsection{Manner accuracy judge}
\label{sec:supp_prompts_judge}
The judge answers the V$\rightarrow$T and T$\rightarrow$V questions of Sec.~\ref{sec:supp_metrics_manner} in separate calls (Fig.~\ref{fig:supp_judge_prompts}).

\begin{promptfigure}
\centering
\newcommand{\judgepromptVtoT}{%
\pf{video}\par\smallskip
You are judging the MANNER in which an everyday kitchen action is performed in a short egocentric (head-worn camera) video clip.\par\smallskip
Action in the clip: ``\pv{cut onion}''.\par\smallskip
Below are 3 statements, numbered 1 to 3. Each one describes a different way of performing this action. They differ in the manner in which the action is done; usually exactly one of them fits a given clip.\par\smallskip
1. \pv{Performs multiple rapid, repeated chopping strokes with the knife.}\\
2. \pv{Cuts through the onion using a back-and-forth sawing motion.}\\
3. \pv{Executes a single, continuous downward press to cut the onion, without sawing or repeated chopping.}\par\smallskip
Choose the ONE statement that best describes the clip. Judge only what is visible in the clip.}%
\newcommand{\judgepromptTtoV}{%
You are judging the MANNER in which an everyday kitchen action is performed in short egocentric (head-worn camera) video clips. You will see 3 clips, labelled A, B and C. All of them show the action ``\pv{cut onion}''.\par\smallskip
[Video A begins]\\ \pf{video}\\{}[Video A ends]\par\smallskip
[Video B begins]\\ \pf{video}\\{}[Video B ends]\par\smallskip
[Video C begins]\\ \pf{video}\\{}[Video C ends]\par\smallskip
Statement: ``\pv{Cuts through the onion using a back-and-forth sawing motion.}''\par\smallskip
The 3 clips show different ways of performing this action. They differ in the manner in which the action is done; usually exactly one of them fits the statement.\par\smallskip
Choose the ONE clip that best shows the action performed as the statement describes. Judge only what is visible in the clips.}%
\newlength{\judgegap}\setlength{\judgegap}{6pt}%
\newlength{\judgeleft}\setlength{\judgeleft}{0.41\textwidth}%
\newlength{\judgeright}\setlength{\judgeright}{\dimexpr\textwidth-\judgeleft-\judgegap\relax}%
{\setlength{\linewidth}{\judgeright}\promptheight{\promptH}{\judgepromptTtoV}}%
\begin{minipage}[t]{\judgeleft}
\promptbox[\promptH]{V$\rightarrow$T: video to statement}{\judgepromptVtoT}
\end{minipage}\hspace{\judgegap}%
\begin{minipage}[t]{\judgeright}
\promptbox[\promptH]{T$\rightarrow$V: statement to video}{\judgepromptTtoV}
\end{minipage}
\captionof{figure}{\textbf{Judge prompts for manner accuracy}, shown for the action \textit{cut onion}. \textit{Left:} V$\rightarrow$T, where the judge picks the statement (1, 2 or 3) that fits one video. \textit{Right:} T$\rightarrow$V, where it picks the video (A, B or C) that fits one statement. \pf{video} marks where a video is inserted, and text filled in per call is shown in colour.}
\label{fig:supp_judge_prompts}
\end{promptfigure}

\promptneedspace{0.4\textheight}
\subsection{Captioning reference clips}
\label{sec:supp_prompts_caption}
$\Phi$ captions the reference clips of a manner for the \emph{Text condition (Ref.\ clips captioned by $\Phi$)} baseline of Sec.~\ref{sec:supp_baselines} (Fig.~\ref{fig:supp_prompt_caption}).

\begin{promptfigure}
\centering
\promptbox{Captioning reference clips}{%
You are shown \pf{n} short video clips from a camera worn on a person's head. In every clip, a person performs the same action: \pf{action}. The clips were selected because the action is performed in the same characteristic manner in all of them. The people and kitchens may be different.\par\smallskip
A MANNER is a choice in HOW the action is executed that does not change its outcome: the same result could be reached another way. It can concern tool usage, hand usage, grasp, object contact point, object placement, motion, or timing, and it must be visible in the video.\\
A manner is NOT: the action itself, the kitchen or scene, the person's appearance, traits or skill, the specific object (brand, color, size), the result or quantity produced, camera motion, or lighting.\par\smallskip
Your task: Find the manner that is shared in all \pf{n} clips and that makes them different from a typical way to perform the action of \pf{action}.\par\smallskip
Your manner sentence goes into a text prompt for a video generation model. The model gets the opening frames of a clip from a different kitchen, and this prompt:\\
\hspace*{1em}``\pf{action prompt} The action is performed in the following manner: ${<}$your manner sentence${>}$''\\
So write the manner sentence like: one or two sentences, present tense, starting with ``The person''.\par\smallskip
Return JSON only:\\
{\ttfamily \{"manner": "<the manner sentence>"\}}}
\captionof{figure}{\textbf{Prompt for captioning reference clips} for the \emph{Text condition (Ref.\ clips captioned by $\Phi$)} baseline, given the \pf{n}${}=N{=}5$ reference clips of a manner, with \pf{action prompt}${}=p_a$.}
\label{fig:supp_prompt_caption}
\end{promptfigure}

\end{document}